\def\arxivversion{1}
\def\hidemarks{1}%
\documentclass[10pt,twocolumn,letterpaper]{article}

\ifdefined\arxivversion
  \usepackage[pagenumbers]{cvpr} %
\else
  \usepackage[review]{cvpr}      %
\fi

\usepackage{iftex}

\usepackage{amsmath}
\usepackage{amssymb}
\usepackage{booktabs}
\usepackage{multirow}
\usepackage{algorithm}
\usepackage{algpseudocode}
\usepackage{graphicx}
\usepackage{xcolor}
\usepackage{colortbl}
\usepackage{tikz}
\usetikzlibrary{arrows.meta,positioning,calc,patterns,shapes.geometric,decorations.pathreplacing}

\definecolor{COurs}{HTML}{E64449}
\definecolor{CRef}{HTML}{4F8CC4}
\definecolor{CFull}{HTML}{3F3F3F}
\definecolor{CVid}{HTML}{D63B3F}
\definecolor{CAct}{HTML}{3F7CB8}
\definecolor{CInk}{HTML}{111111}
\definecolor{CInkTwo}{HTML}{3A3A3A}
\definecolor{CMuted}{HTML}{6B7583}
\definecolor{CGrid}{HTML}{E6E9EE}
\definecolor{CGray}{HTML}{8E8E8E}
\definecolor{CInf}{HTML}{F2B134}   %
\definecolor{CFrz}{HTML}{3A9A55}   %
\definecolor{PBg}{HTML}{EAF4FC}
\definecolor{PFrame}{HTML}{2B2B2B}
\definecolor{PGrid}{HTML}{BCCAD8}

\newcommand{\dlab}{\mathcal{D}_{\mathrm{VA}}}
\newcommand{\dunl}{\mathcal{D}_{\mathrm{V}}}
\newcommand{\Lvid}{\mathcal{L}_{\mathrm{vid}}}
\newcommand{\Lact}{\mathcal{L}_{\mathrm{act}}}

\newcommand{\hlrow}{\rowcolor{PBg}}

\newcommand{\figfont}{\rmfamily\small}
\newcommand{\figfontS}{\rmfamily\footnotesize}
\newcommand{\fighdr}{\rmfamily\small\bfseries}
\tikzset{
  pbg/.style={fill=PBg,draw=none},
  pframe/.style={draw=PFrame,line width=0.5pt},
  pgrid/.style={draw=PGrid,line width=0.4pt,dash pattern=on 2pt off 1.5pt},
  ptick/.style={font=\figfontS,text=CInk,inner sep=2pt},
  pline/.style={line width=1.5pt,line join=round,line cap=round},
  pleg/.style={draw=black!25,fill=white,rounded corners=2pt,line width=0.4pt,inner sep=2.5pt,font=\figfont,text=CInk},
  phdr/.style={anchor=west,font=\fighdr,text=CInk,inner sep=0pt}}
\newcommand{\mkC}[3]{\filldraw[fill=#1,draw=#1!65!black,line width=0.5pt] (#2,#3) circle (2.5pt);}
\newcommand{\mkS}[3]{\filldraw[fill=#1,draw=#1!65!black,line width=0.5pt] (#2,#3) ++(-2.3pt,-2.3pt) rectangle ++(4.6pt,4.6pt);}
\newcommand{\mkT}[3]{\filldraw[fill=#1,draw=#1!65!black,line width=0.5pt,line join=round] (#2,#3) ++(0,3.1pt) -- ++(-2.8pt,-4.7pt) -- ++(5.6pt,0) -- cycle;}
\newcommand{\mkD}[3]{\filldraw[fill=#1,draw=#1!65!black,line width=0.5pt,line join=round] (#2,#3) ++(0,3.2pt) -- ++(-2.9pt,-3.2pt) -- ++(2.9pt,-3.2pt) -- ++(2.9pt,3.2pt) -- cycle;}
\newcommand{\mkCo}[3]{\filldraw[fill=white,draw=#1,line width=1pt] (#2,#3) circle (2.2pt);}

\newcommand{\mkc}[3]{\filldraw[fill=#1,draw=#1!65!black,line width=0.4pt] (#2,#3) circle (1.7pt);}
\newcommand{\mks}[3]{\filldraw[fill=#1,draw=#1!65!black,line width=0.4pt] (#2,#3) ++(-1.6pt,-1.6pt) rectangle ++(3.2pt,3.2pt);}
\newcommand{\mkt}[3]{\filldraw[fill=#1,draw=#1!65!black,line width=0.4pt,line join=round] (#2,#3) ++(0,2.2pt) -- ++(-1.95pt,-3.3pt) -- ++(3.9pt,0) -- cycle;}
\newcommand{\mkco}[3]{\filldraw[fill=white,draw=#1,line width=0.7pt] (#2,#3) circle (1.5pt);}
\newcommand{\mkso}[3]{\filldraw[fill=white,draw=#1,line width=0.7pt] (#2,#3) ++(-1.45pt,-1.45pt) rectangle ++(2.9pt,2.9pt);}
\newcommand{\mkto}[3]{\filldraw[fill=white,draw=#1,line width=0.7pt,line join=round] (#2,#3) ++(0,2pt) -- ++(-1.75pt,-3pt) -- ++(3.5pt,0) -- cycle;}
\newcommand{\lgs}[2]{\tikz[baseline=-0.6ex,sharp corners]{\draw[#1] (0,0) -- (0.5,0); #2}}

\usepackage{placeins} %
\usepackage{tabularx} %
\AtEndPreamble{%
  \crefname{appendix}{Sec.}{Secs.}\Crefname{appendix}{Section}{Sections}%
  \crefname{subappendix}{Sec.}{Secs.}\Crefname{subappendix}{Section}{Sections}%
  \crefname{subsubappendix}{Sec.}{Secs.}\Crefname{subsubappendix}{Section}{Sections}%
}
\newif\ifshowmarks \showmarkstrue
\ifdefined\hidemarks \showmarksfalse \fi

\newif\ifsecondwam   %
\newif\ifprospective %
\secondwamtrue \prospectivetrue %
\ifdefined\withsecondwam \secondwamtrue \fi
\ifdefined\withprospective \prospectivetrue \fi
\newif\ifstepsbody
\stepsbodytrue
\ifdefined\withstepsbody \stepsbodytrue \fi

\definecolor{cvprblue}{rgb}{0.21,0.49,0.74}
\usepackage[pagebackref,breaklinks,colorlinks,allcolors=cvprblue]{hyperref}

\def\confName{CVPR}
\def\confYear{2027}

\title{World Action Models Are Strong Semi-Supervised Imitation Learners}

\author{Jiachen Jiang \quad Zheda Mai \quad Huminhao Zhu \quad Yifei Yao \quad Zhihui Zhu\\
The Ohio State University\\
{\tt\small \{jiang.2880, mai.145, zhu.4228, yao.1300, zhu.3440\}@osu.edu}
}

\newcommand{\oscCosmosTrackRows}{%
Few-action & 45.0 & 24.7 & 39.4 & 43.5 & 22.8 & 35.1 \\
\hlrow Mixed & 66.0 & 33.3 & 51.2 & 62.4 & 28.5 & 48.3 \\
All-action & 69.5 & 34.4 & 52.8 & 68.2 & 30.4 & 51.1 \\
}
\newcommand{\oscSeedRows}{%
Control (old data only) & 42.9 & 48.2 & 44.3 & 50.2 \\
+ videos & 63.7 & 68.9 & 64.7 & 65.2 \\
+ videos + 10 actions per task & 66.6 & 76.7 & 62.8 & 76.0 \\
}
\newcommand{\oscProspectiveRows}{%
\multicolumn{4}{@{}l}{\textit{New layouts}} \\
\;Control (old data only) & 61.8 & 77.7 & 13.5 \\
\;+ videos & 67.2 & 78.4 & 14.1 \\
\;+ videos + 10 actions per task & 65.3 & 78.9 & 12.1 \\
\midrule
\multicolumn{4}{@{}l}{\textit{New appearance}} \\
\;Control (old data only) & 42.9 & 48.2 & 25.8 \\
\;+ videos & 63.7 & 68.9 & 17.5 \\
\;+ videos + 10 actions per task & 66.6 & 76.7 & 12.7 \\
}
\newcommand{\oscChainRows}{%
Control (old data only) & 61.8 & 77.7 & 41.6 & 52.1 & 16.6 & 20.0 & 81.4 & 63.6 & 40.8 \\
Videos & 67.2 & 78.4 & 55.2 & 68.7 & 46.2 & 51.3 & 82.4 & 67.4 & 60.4 \\
Videos + 10 actions per task & 65.3 & 78.9 & 52.9 & 75.2 & 52.5 & 63.4 & 81.8 & 69.0 & 55.2 \\
}
\newcommand{\oscStepsRows}{%
None (control) & 61.8 & 41.6 & 16.6 & 81.4 \\
\hlrow 100 per task and step & 67.2 & 55.2 & 46.2 & 82.4 \\
}
\newcommand{\oscPredictRows}{%
VLABench: new layouts & 10.5 & 13.0 & 1.2 & 78.4 & 78.9 \\
VLABench: unseen objects & 12.1 & 17.8 & 1.5 & 68.7 & 75.2 \\
VLABench: new room & 10.5 & 22.7 & 2.2 & 68.9 & 76.7 \\
}
\newcommand{\oscLORKnown}{11.4}
\newcommand{\oscLORNew}{20.7}
\newcommand{\oscLORRatio}{1.8}
\newcommand{\oscLORVid}{51.3}
\newcommand{\oscLORAct}{63.4}
\newcommand{\oscMainSeedRows}{%
\hlrow Mixed, second run & 84.2 & 42.6 & 62.7 & 74.4 & 44.9 & 61.8 \\
All-action, second run & 83.4 & 42.6 & 57.7 & 73.0 & 50.3 & 61.4 \\
}
\newcommand{\oscComposeMain}{16.1 & 33.2 & 28.8 & 43.1 & 43.1}
\begin{document}
\twocolumn[{%
\renewcommand\twocolumn[1][]{#1}%
\ifdefined\arxivversion\vspace{-14pt}\fi%
\maketitle
\vspace{-2.4em}
\begin{center}
\captionsetup{type=figure}
\resizebox{\textwidth}{!}{\begin{tikzpicture}[font=\figfont,
  flow/.style={-{Stealth[length=5pt]},line width=1.0pt,draw=CInkTwo},
  lab/.style={text=CInk,inner sep=1pt,align=center},
  alab/.style={text=CInk,inner sep=1.5pt,anchor=south},
  rowl/.style={anchor=east,text=CInk,align=right,inner sep=1pt},
  op/.style={text=CInk,font=\Large},
  ubrace/.style={decorate,decoration={brace,mirror,amplitude=4pt},line width=0.9pt},
  blab/.style={anchor=north,inner sep=1pt,font=\figfont\bfseries},
  stage/.style={fill=PBg,draw=PGrid,line width=0.7pt,rounded corners=4pt},
  shdr/.style={anchor=north,font=\fighdr,text=CInk,inner sep=0pt}]
\newcommand{\frameicon}[2]{%
  \draw[fill=white,draw=CVid,line width=0.8pt,rounded corners=1.2pt] ({#1},{#2}) rectangle ({#1+0.7},{#2+0.52});
  \draw[CVid!75,line width=0.5pt] ({#1+0.07},{#2+0.15}) -- ({#1+0.63},{#2+0.15});
  \fill[CVid] ({#1+0.49},{#2+0.205}) circle (0.045);}
\newcommand{\actionicon}[2]{%
  \draw[fill=white,draw=CAct,line width=0.8pt,rounded corners=1.2pt] ({#1},{#2}) rectangle ({#1+0.4},{#2+0.52});
  \fill[CAct] ({#1+0.1},{#2+0.41}) circle (0.03);
  \draw[-{Stealth[length=2.3pt]},CAct,line width=0.75pt] ({#1+0.1},{#2+0.41}) .. controls ({#1+0.28},{#2+0.44}) and ({#1+0.36},{#2+0.26}) .. ({#1+0.27},{#2+0.1});}
\newcommand{\noactionicon}[2]{%
  \draw[draw=CGray,dashed,line width=0.7pt,rounded corners=1.2pt] ({#1},{#2}) rectangle ({#1+0.4},{#2+0.52});}
\newcommand{\demoslot}[3]{%
  \ifnum#3=2 \else
    \frameicon{#1}{#2}\ifnum#3=1 \actionicon{#1+0.75}{#2}\else \noactionicon{#1+0.75}{#2}\fi
  \fi}
\newcommand{\wamicon}[2]{%
  \draw[fill=white,draw=CInkTwo!70,line width=0.8pt,rounded corners=3pt] ({#1-1.27},{#2-0.5}) rectangle ({#1+1.27},{#2+0.5});
  \node[rounded corners=2pt,draw=CVid,fill=CVid!10,line width=0.7pt,minimum width=1.0cm,minimum height=0.7cm,align=center,inner sep=1pt,text=CInk] at ({#1-0.63},{#2}) {video\\[-2pt]expert};
  \node[rounded corners=2pt,draw=CAct,fill=CAct!10,line width=0.7pt,minimum width=1.0cm,minimum height=0.7cm,align=center,inner sep=1pt,text=CInk] at ({#1+0.63},{#2}) {action\\[-2pt]expert};
  \draw[-{Stealth[length=3pt]},line width=0.7pt,draw=CInkTwo] ({#1-0.11},{#2}) -- ({#1+0.11},{#2});}
\newcommand{\successbar}[4]{%
  \begin{scope}
  \clip[rounded corners=2pt] ({#1-1.25},{#2-0.17}) rectangle ({#1+0.65},{#2+0.17});
  \fill[#4] ({#1-1.25},{#2-0.17}) rectangle ({#1-1.25+1.9*#3/100},{#2+0.17});
  \end{scope}
  \draw[draw=CInkTwo,line width=0.6pt,rounded corners=2pt,fill opacity=0] ({#1-1.25},{#2-0.17}) rectangle ({#1+0.65},{#2+0.17});
  \node[anchor=west,font=\figfont\bfseries,text=CInk,inner sep=1pt] at ({#1+0.74},{#2}) {#3};}
\definecolor{CGood}{HTML}{2E9E4F}\definecolor{CBad}{HTML}{C9302C}
\newcommand{\markgood}[2]{%
  \fill[CGood] ({#1},{#2}) circle (0.17);
  \draw[white,line width=1.3pt,line cap=round,line join=round] ({#1-0.09},{#2-0.005}) -- ({#1-0.03},{#2-0.075}) -- ({#1+0.09},{#2+0.08});}
\newcommand{\markbad}[2]{%
  \fill[CBad] ({#1},{#2}) circle (0.17);
  \draw[white,line width=1.3pt,line cap=round] ({#1-0.075},{#2-0.075}) -- ({#1+0.075},{#2+0.075});
  \draw[white,line width=1.3pt,line cap=round] ({#1-0.075},{#2+0.075}) -- ({#1+0.075},{#2-0.075});}
\newcommand{\datarow}[9]{%
  \node[rowl] at (2.45,{#1+0.26}) {#2};
  \demoslot{2.8}{#1}{#3} \demoslot{4.05}{#1}{#4} \demoslot{5.3}{#1}{#5} \demoslot{6.55}{#1}{#6} \demoslot{7.8}{#1}{#7}
  \draw[flow] (9.13,{#1+0.26}) -- (9.97,{#1+0.26});
  \node[alab] at (9.55,{#1+0.32}) {train};
  \draw[flow] (12.98,{#1+0.26}) -- (14.17,{#1+0.26});
  \node[alab] at (13.575,{#1+0.32}) {evaluate};
  \successbar{15.98}{#1+0.26}{#8}{#9}}
\draw[stage] (2.62,-0.08) rectangle (9.1,4.37);
\node[shdr] at (5.86,4.25) {Training demonstrations};
\draw[stage] (10.0,-0.08) rectangle (12.95,4.37);
\node[shdr] at (11.475,4.25) {World action model};
\draw[stage] (14.2,-0.08) rectangle (18.4,4.37);
\node[shdr] at (16.3,4.25) {Success on VLABench (\%)};
\datarow{3.04}{few video-action}{1}{2}{2}{2}{2}{44.0}{CRef}
\markbad{17.72}{3.30}
\node[lab,anchor=south] at (3.15,3.59) {video};
\node[lab,anchor=south west] at (3.56,3.59) {action};
\datarow{1.86}{few video-action\\+ many video-only}{1}{0}{0}{0}{0}{60.5}{COurs}
\markgood{17.72}{2.12}
\draw[ubrace,draw=CAct] (2.8,1.76) -- (3.95,1.76);
\node[blab,text=CAct,anchor=north west] at (2.74,1.56) {video-action data};
\draw[ubrace,draw=CVid] (4.05,1.76) -- (8.95,1.76);
\node[blab,text=CVid] at (6.5,1.56) {video-only data};
\datarow{0.62}{all video-action}{1}{1}{1}{1}{1}{60.2}{CFull}
\markgood{17.72}{0.88}
\draw[ubrace,draw=CAct] (2.8,0.52) -- (8.95,0.52);
\node[blab,text=CAct] at (5.875,0.32) {video-action data};
\node[text=CInk,inner sep=0pt,font=\Large\boldmath] at (17.09,1.50) {$\approx$};
\wamicon{11.475}{2.22}
\node[lab,anchor=north,font=\figfontS] at (11.475,1.62) {same model and recipe};
\end{tikzpicture}}
\vspace{-0.4em}
\caption{\textbf{Most demonstrations need no action labels for world action models.}
A world action model (WAM) trained on few video-action demonstrations (top, the \emph{few-action model}) falls far behind one trained with the actions of every demonstration (bottom, the \emph{all-action model}).
Adding the remaining demonstrations as video-only demonstrations closes this gap (middle, the \emph{mixed model}).
The bars give success rates on VLABench with 20\% video-action demonstrations, averaged over five tracks.}
\label{fig:teaser}
\end{center}
\vspace{0.1em}
}]

\begin{abstract}
World action models (WAMs) jointly predict future video and robot actions, but post-training them relies on costly teleoperated actions for every demonstration.
Semi-supervised imitation learning (SSIL) instead learns from a small set of video-action demonstrations and a much larger set of video-only demonstrations of the same tasks.
We show on two simulated benchmarks that a WAM post-trained in this setting matches one post-trained with all actions, whereas the small video-action set alone falls far behind.
Unlike earlier SSIL methods, the WAM needs no inferred actions.
To understand the mechanism, we design probes and causal tests and find that the two parts of the policy need different amounts of data to generalize.
Future prediction maps the current frame to an imagined future and needs many videos, which many video-only demonstrations supply.
The action readout maps this future to actions and needs only a few video-action demonstrations.
This suggests a collection rule: for a new condition, record video-only demonstrations first and add a few video-action demonstrations only where the readout does not transfer.
\end{abstract}

\section{Introduction}
\label{sec:intro}

Robot policies learn manipulation by imitation: they are trained to reproduce the actions of an expert in recorded demonstrations~\cite{chi2023diffusionpolicy,brohan2023rt2,kim2024openvla,black2024pi0}.
On a real robot these actions come from teleoperation and are the costly part of the data: the DROID dataset~\cite{khazatsky2024droid} took 50 collectors 12 months for 76,000 demonstrations.
A video-only demonstration without actions is easier to collect.
It can come from another arm or another controller or from a human video edited to show a robot in place of the arm~\cite{lepert2025phantom}.
So far such action-free video has mostly served pretraining~\cite{wu2023gr1,ye2025lapa,bu2025univla,zhu2025uwm,wang2026openwam}.
It improves the model that is later fine-tuned, but fine-tuning on the target tasks typically still uses the actions of every demonstration.
We study this fine-tuning stage in the setting of semi-supervised imitation learning (SSIL)~\cite{baker2022vpt,morin2026ssil}: a few video-action demonstrations of the target tasks and many video-only ones from the same distribution, with their action labels removed.

Earlier SSIL methods use the video-only demonstrations along two routes.
The first trains an inverse dynamics model (IDM) on the video-action demonstrations, labels the video-only ones with pseudo-actions, and then trains the policy on both~\cite{torabi2018bco,baker2022vpt,morin2026ssil}.
The second learns latent actions between the frames of the videos and then maps them to real actions~\cite{schmidt2024lapo,ye2025lapa,liang2025clam}.
Both routes add separately trained models to the policy, such as an IDM, a forward dynamics model or a latent-action decoder, which makes the methods complex, and the policy inherits the errors of the inferred labels.
Recent world action models (WAMs) jointly generate future video and robot actions~\cite{guo2024pad,zhu2025uwm,li2025uva,ye2026dreamzero,kim2026cosmospolicy,wang2026openwam}.
A WAM is often one model with a video expert and an action expert~\cite{wang2026openwam,yuan2026fastwam}, coupled through attention: the action expert attends to the future that the video expert imagines.
Since a WAM predicts video itself, we ask whether it needs such labels at all: \emph{in the semi-supervised setting, can it learn from the video-only demonstrations of its target tasks directly?}

\begin{figure*}[t]
\centering
\input{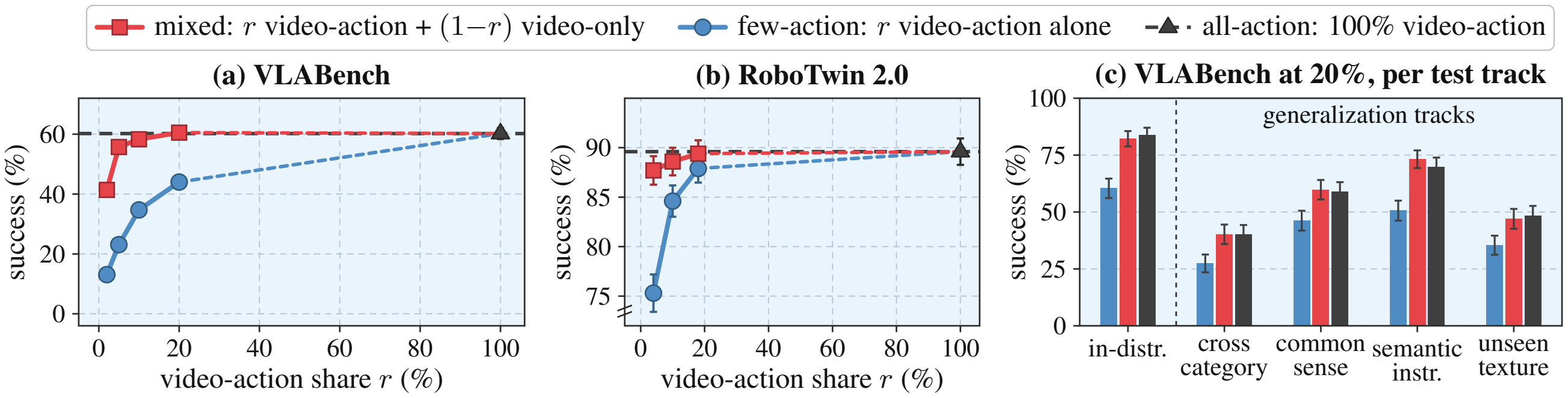}
\caption{\textbf{With video-only demonstrations, few video-action demonstrations suffice on both benchmarks.}
Success rate (\%) against the share $r$ of video-action demonstrations on (a) VLABench and (b) RoboTwin~2.0: success stays within 2 points of the all-action model (dashed line) down to 10\% and 4\%.
(c) On VLABench, the mixed model matches the all-action model not only on the in-distribution track but also on all four generalization tracks.}
\label{fig:main}
\end{figure*}

Our experiments show that a WAM fine-tuned on a few video-action demonstrations and many video-only ones matches one fine-tuned with the actions of every demonstration (\cref{sec:result}).
We remove the action labels of 90\% of the demonstrations on VLABench~\cite{zhang2024vlabench} and of 96\% on RoboTwin~2.0~\cite{chen2026robotwin2}.
The \emph{mixed model} trained on both kinds of demonstrations stays within 2 points of the \emph{all-action model} on average.
The \emph{few-action model} trains on the remaining video-action demonstrations alone and falls far behind (\cref{fig:teaser,fig:main}).
Moreover, we find that the videos need neither a separate IDM nor latent actions for a WAM.
In the semi-supervised setting, first inferring pseudo-action labels for the videos with an IDM and then training on them by imitation does not improve performance.
We also reproduce two latent-action methods (LAPA~\cite{ye2025lapa} and CLAM~\cite{liang2025clam}) on the same WAM, and both end well below the mixed model which trains on the videos directly (\cref{tab:breadth}). Imagining the future at inference is an important condition for this result.
A current-frame policy~\cite{yuan2026fastwam} which imagines no future behaves differently: the videos still help, but the policy stays below its all-action version and benefits from inferred pseudo-actions (\cref{fig:designs}).
\looseness=-1 %

Interestingly, for most demonstrations the model only learns how the video changes, yet the policy outputs the right actions.
We therefore study the mechanism behind it (\cref{sec:factors}).
The policy of a WAM has two parts.
\emph{Future prediction} imagines how the scene will change from the current frame and the instruction.
The \emph{action readout} maps the current frame and the imagined future to actions.
We hypothesize that the two parts need different amounts of data to generalize.
The future is high-dimensional, so learning to predict it takes many demonstrations.
A predicted future already shows how the gripper moves, so reading out low-dimensional actions is simpler and takes few demonstrations.
To test this hypothesis, we design two probes: one measures the error of the imagined future and the other the error of the actions read from a recorded future.
The probes support the hypothesis: with few video-action demonstrations the readout error already nears the level of the all-action model, whereas the future-prediction error does so only with many videos (\cref{fig:factorshare}).
Beyond the probes, we run causal experiments that intervene on each part, which also support the hypothesis (\cref{sec:factors-causal}).

This mechanism points to a data collection rule for taking a model from the conditions it knows to new ones (\cref{sec:collect}).
First, record video-only demonstrations of a new condition, from which future prediction learns it.
Second, record a few video-action demonstrations of it and probe the action readout on them: if it stays accurate, the videos are enough, and if it does not, add more video-action demonstrations (\cref{fig:rule}).
We test the first step in a continual learning setting that extends one deployed model three times in a row: to new layouts, then also to unseen objects, and then also to a new room (\cref{fig:steps}).
Each step adds only video-only demonstrations of its new condition to all the data before it; success in the new condition rises at every step and does not fall in the earlier ones (\cref{tab:steps}).
For the second step, we compare two cases.
In new layouts, the readout stays accurate, and video-action demonstrations add nothing to the videos.
In the randomized scenes of RoboTwin~2.0, the readout error is four times that of clean scenes, and adding a few video-action demonstrations of these scenes doubles the success (\cref{tab:regions,tab:predict}).
Videos of two changes also compose: recorded separately, they help as much as videos of the combination.
\looseness=-1 %

\section{Related Work}
\label{sec:related}

\noindent\textbf{World action models and video data.}
WAMs and predictive inverse dynamics models jointly predict future video and actions~\cite{guo2024pad,zhu2025uwm,li2025uva,cen2025worldvla,liang2025videopolicy,pai2026mimicvideo,zhou2026tau0wm,guo2026xwam,ye2026dreamzero,kim2026cosmospolicy,wang2026openwam,tian2024seer}.
Many policies already train on action-free video of humans, other robots or other tasks, for pretraining~\cite{wu2023gr1,cheang2024gr2,grauman2022ego4d,ye2025lapa,bu2025univla,padalkar2023openx} or as a co-trained video objective~\cite{guo2024pad,zhu2025uwm,li2025uva}.
Most keep the actions of every target-task demonstration; the exceptions train the video model on action-free video of the evaluated tasks in a separate stage before supervised action training~\cite{hu2026bagelvla,chen2026mvwam}, or transfer a WAM to new tasks: DreamZero co-trains on videos of unseen tasks from another robot or from humans~\cite{ye2026dreamzero}, Video Policy uses action-free video of novel tasks~\cite{liang2025videopolicy}, and, concurrently with our work, WorldBridge co-trains on videos of new tasks with few labeled demonstrations~\cite{cen2026worldbridge}.
These works show that action-free video helps a joint video-action model.
We ask what they leave open: we withhold the actions of most target-task demonstrations from an existing WAM and measure how few suffice against IDM and latent-action baselines on the same model (\cref{sec:result}), explain why (\cref{sec:factors}) and derive what to collect (\cref{sec:collect}).

\noindent\textbf{Learning from video-only demonstrations of the target tasks.}
Few video-action and many video-only demonstrations of the same tasks define semi-supervised imitation learning (SSIL)~\cite{baker2022vpt,morin2026ssil}, after semi-supervised learning in vision~\cite{chen2020simclrv2}, a case of learning from observation~\cite{torabi2019ifo,liu2018ifo}.
SSIL methods label video without actions with an IDM trained on action-labeled data~\cite{torabi2018bco,baker2022vpt,jang2025dreamgen} or with latent actions~\cite{schmidt2024lapo,bruce2024genie,ye2025lapa,nikulin2025laom,liang2025clam,zhang2026rlawm}, convert the frames of a video or image model into actions~\cite{du2023unipi,ko2024avdc,black2024susie}, or condition the policy on a separately trained model of video features or point tracks~\cite{hu2025vpp,wen2024atm,collins2025amplify}.
These methods reach the video-only demonstrations through inferred actions, so the gain depends on how well an IDM can be learned from few video-action demonstrations~\cite{morin2026ssil}, or through an added model.
We train the WAM itself on the frames; LAPA and CLAM are our baselines (\cref{sec:result-idm}).

\section{Problem Setup}
\label{sec:setup}

\noindent\textbf{Semi-supervised post-training.}
A demonstration of one task execution records the frames $f_{0:T}$, the robot states $s_{0:T}$, the actions $a_{0:T}$ and the instruction $L$.
As in SSIL, we split $N$ expert demonstrations by a share $r$ into video-action demonstrations $\dlab$ and video-only demonstrations $\dunl$:
\begin{equation}
\begin{aligned}
\dlab&=\big\{(f_{0:T},s_{0:T},a_{0:T},L)_i\big\}_{i=1}^{rN},\\
\dunl&=\big\{(f_{0:T},L)_j\big\}_{j=1}^{(1-r)N}.
\end{aligned}
\label{eq:data}
\end{equation}
We compare three models that differ only in their training set: the \emph{few-action model} trains on $\dlab$ alone, the \emph{mixed model} on $\dlab$ and $\dunl$, and the \emph{all-action model} on all $N$ demonstrations with their actions.
All three train on windows $w=(f_0,F,c,A)$ of $h$ steps, which hold the current frame $f_0$, the recorded future $F=f_{1:h}$, the conditioning $c=(s_0,L)$ and the action chunk $A=a_{0:h-1}$.
\looseness=-1 %

\noindent\textbf{World action model.}
The WAM follows OpenWAM~\cite{wang2026openwam}: a video expert $u_\theta$, which works on the latents of a frozen video autoencoder (we keep the symbols $f_0$ and $F$ for them), and an action expert $v_\psi$ with separate weights train with flow matching~\cite{lipman2023flow}.
With noise levels $\tau,\sigma\in[0,1]$ and Gaussian noise $\varepsilon_F,\varepsilon_A$, the video expert predicts the velocity $\varepsilon_F-F$ of the noised future $F^\tau=(1-\tau)F+\tau\varepsilon_F$ from $f_0$, $F^\tau$ and $c$.
The action expert predicts the velocity $\varepsilon_A-A$ of the noised chunk $A^\sigma=(1-\sigma)A+\sigma\varepsilon_A$ from the video features $\Phi_\theta(f_0,F^\tau,\tau;c)$ and $c$, and these targets define the video loss $\Lvid(\theta;w)$ and the action loss $\Lact(\theta,\psi;w)$ (\cref{sec:supp-wam}).
For a faster policy we follow NAVA-WAM~\cite{an2026navawam}: the video expert runs once per action chunk, so the future is imagined once and not at every denoising step.
The attention changes accordingly from mutual to one-way: the action tokens attend to the video tokens, and no video token attends to the actions.
Hence $\Lvid$ depends on neither $A$ nor $\psi$, whereas $\Lact$ also trains the video expert.
Because $\Lvid$ needs only frames, the mixed model minimizes, in one stage,
\begin{equation}
\mathcal{L}(\theta,\psi)=\mathbb{E}_{w\in\dlab}\big[\Lvid+\Lact\big]+\mathbb{E}_{w\in\dunl}\big[\Lvid\big].
\label{eq:total}
\end{equation}
During training, each batch draws half of its samples from $\dlab$ and half from $\dunl$ at random. At test time, the video expert runs once, with pure noise in place of the future ($\tau{=}1$).
We call the features of this pass the \emph{imagined future}; the action expert attends to them while it denoises the chunk in $K{=}10$ steps.

\noindent\textbf{Benchmarks and training.}
We use two simulated benchmarks with scripted experts (\cref{sec:supp-bench}).
VLABench~\cite{zhang2024vlabench} provides ten tabletop tasks for a Franka arm; a share of 20\% keeps the actions of 100 demonstrations per task.
We test on its \emph{in-distribution} track (Track~1), which samples new scenes from the training distribution, and on four \emph{generalization} tracks, which change the object categories and layouts, the instructions, or the room and textures.
RoboTwin~2.0~\cite{chen2026robotwin2} provides 50 bimanual tasks with demonstrations in clean and randomized scenes.
Every model post-trains (fine-tunes on the target tasks) the released OpenWAM-$\alpha$ checkpoint~\cite{wang2026openwam}, whose pretraining data contain no scenes of either benchmark (\cref{sec:supp-model}).

\section{Main Result: Most Demonstrations Need No Action Labels}
\label{sec:result}

We ask how few video-action demonstrations suffice (\cref{sec:result-main}), whether inferred or latent actions help (\cref{sec:result-idm}), and which policy design the result requires (\cref{sec:tests-future}).

\subsection{Few video-action demonstrations suffice}
\label{sec:result-main}\label{sec:result-share}

On the mean of the five VLABench tracks, the mixed model stays within 2 points of the all-action model down to 10\% video-action demonstrations and falls behind below that share (\cref{fig:main}a).
On the mean of the two RoboTwin~2.0 scene types, 4\% suffice (\cref{fig:main}b).
The few-action model falls far behind at every VLABench share and at 4\% on RoboTwin~2.0, and behind at 10\%.
The match holds beyond the in-distribution track: on each of the four generalization tracks, video-only demonstrations raise the 20\% few-action model to the level of the all-action model (\cref{fig:main}c).
\ifsecondwam
We run the same experiment at 20\% on a WAM built on the Edge model of Cosmos~3~\cite{nvidia2026cosmos3}.
There, the video-only demonstrations raise success well above the few-action model too (\cref{tab:cosmos,sec:supp-cosmos}).
\fi

\subsection{WAM needs no separate IDM or latent actions}
\label{sec:result-idm}\label{sec:tests-idm}\label{sec:tests}

SSIL methods give the video-only demonstrations action labels.
To test whether such labels help the mixed model, we compare it with two families of baselines that use these demonstrations (\cref{tab:breadth}).
The first trains an IDM on the video-action demonstrations, labels the video-only ones with pseudo-actions and trains the policy on both.
The second learns latent actions from the videos.
These tests and those of \cref{sec:tests-future,sec:factors-causal} use the in-distribution track.

\noindent\textbf{Inferred actions from an IDM are not needed.}
We infer actions for the video-only demonstrations with two IDMs and add them to the mixed model as action targets (\cref{tab:breadth}).
A \emph{separate model as IDM} is a second model trained on the video-action demonstrations to infer the actions between recorded frames, as in VPT and DreamGen~\cite{baker2022vpt,jang2025dreamgen}.
With the \emph{WAM itself as IDM}, its own action expert reads the actions from the recorded future frames instead of imagined ones.
Actions inferred by either IDM do not raise the success of the mixed model, and the same holds with fewer video-action demonstrations (\cref{tab:labels-share}).
The inferred actions do not help because the WAM is already an IDM on the video-action demonstrations: at the clean end of its noise schedule, its action expert maps the current frame and the future frames to actions.
A separate IDM learns from the same demonstrations, so its labels tell the policy nothing new.
No separate IDM is needed.

\begin{figure*}[t]
\centering
\begin{tikzpicture}[font=\figfont,
  expert/.style={rounded corners=1.5pt,line width=0.8pt,minimum width=2.0cm,minimum height=0.62cm,align=center,inner sep=1pt,text=CInk},
  frame/.style={rounded corners=0.6pt,line width=0.7pt,minimum width=0.45cm,minimum height=0.42cm,inner sep=0pt,text=CInk},
  act/.style={rounded corners=2mm,line width=0.7pt,minimum width=0.8cm,minimum height=0.42cm,inner sep=0pt,text=CInk},
  flow/.style={-{Stealth[length=4pt]},line width=0.8pt,draw=CInkTwo},
  val/.style={anchor=west,text=CInk,font=\figfontS,inner sep=1.5pt}]
\node[pleg,anchor=south] at (8.7,3.3) {\lgs{draw=none}{\mkC{CRef}{0.25}{0}}\hspace{2pt}few-action (20\%)\hspace{8pt}%
  \lgs{draw=none}{\mkS{COurs}{0.25}{0}}\hspace{2pt}mixed (+ 80\% video-only)\hspace{8pt}%
  \lgs{draw=none}{\mkD{CInf}{0.25}{0}}\hspace{2pt}mixed + inferred actions\hspace{8pt}%
  \lgs{draw=none}{\mkT{CFull}{0.25}{0}}\hspace{2pt}all-action};
\newcommand{\expertblock}[5]{%
  \draw[rounded corners=1.5pt,line width=0.6pt,draw=#5!45,fill=white] ({#1-1.0+0.07},{#2-0.31+0.07}) rectangle ({#1+1.0+0.07},{#2+0.31+0.07});
  \node[expert,draw=#5,fill=#5!10] at (#1,#2) {#3\\[-1.5pt]{\figfontS\color{black!70}#4}};}
\newcommand{\panel}[3]{%
  \begin{scope}[xshift=#1cm]
  \node[phdr] at (0,2.95) {#2};
  \ifnum#3=1
    \node[frame,draw=CInkTwo,fill=black!12] at (0.25,2.15) {$f_0$};
    \node[frame,minimum width=0.7cm,draw=CVid,dashed,fill=CVid!8] at (0.85,2.15) {$f_{1:h}$};
  \else
    \node[frame,draw=CInkTwo,fill=black!12] at (0.95,2.15) {$f_0$};
  \fi
  \draw[flow] (1.22,2.15) -- (1.43,2.15);
  \expertblock{2.45}{2.15}{video expert}{1 pass}{CVid}
  \draw[flow] (2.45,1.83) -- (2.45,1.29);
  \node[act,draw=CInkTwo,dashed] at (0.83,0.95) {$A^{\sigma}$};
  \draw[flow] (1.23,0.95) -- (1.43,0.95);
  \expertblock{2.45}{0.95}{action expert}{$K$ steps}{CAct}
  \draw[flow] (3.45,0.95) -- (3.6,0.95);
  \node[act,draw=CInkTwo,fill=black!12] at (4.02,0.95) {$A$};
  \fill[pbg] (4.95,0.62) rectangle (8.305,2.6);
  \foreach \v in {50,60,70,80,90,100} {\draw[pgrid] ({4.95+0.061*(\v-45)},0.62) -- ({4.95+0.061*(\v-45)},2.6);
    \draw[pframe] ({4.95+0.061*(\v-45)},0.62) -- ++(0,-0.07);
    \node[anchor=north,ptick] at ({4.95+0.061*(\v-45)},0.55) {\v};}
  \node[anchor=north,text=CInk,inner sep=1pt] at (6.63,0.2) {success (\%)};
  \end{scope}}
\newcommand{\res}[7]{%
  \draw[#6,line width=1.6pt,line cap=round] ({#1+4.95+0.061*(#4-45)},#2) -- ({#1+4.95+0.061*(#5-45)},#2);
  #7{#6}{{#1+4.95+0.061*(#3-45)}}{#2}
  \node[val] at ({#1+4.95+0.061*(#5-45)},#2) {#3};}
\panel{0}{(a) Current-frame policy}{0}
\res{0}{2.32}{55.5}{51.2}{59.9}{CRef}{\mkC}
\res{0}{1.87}{70.2}{66.2}{74.2}{COurs}{\mkS}
\res{0}{1.42}{74.4}{70.6}{78.2}{CInf}{\mkD}
\draw[PFrame,line width=0.4pt,dash pattern=on 1pt off 1.5pt] (4.95,1.195) -- (8.305,1.195);
\res{0}{0.97}{77.8}{74.1}{81.4}{CFull}{\mkT}
\draw[pframe] (4.95,0.62) rectangle (8.305,2.6);
\panel{8.85}{(b) Imagined-future policy {\normalfont\figfont(used in our main setting)}}{1}
\res{8.85}{2.32}{60.4}{56.1}{64.8}{CRef}{\mkC}
\res{8.85}{1.87}{81.8}{78.4}{85.2}{COurs}{\mkS}
\res{8.85}{1.42}{80.4}{76.9}{83.9}{CInf}{\mkD}
\draw[PFrame,line width=0.4pt,dash pattern=on 1pt off 1.5pt] (13.8,1.195) -- (17.155,1.195);
\res{8.85}{0.97}{83.8}{80.6}{87.0}{CFull}{\mkT}
\draw[pframe] (13.8,0.62) rectangle (17.155,2.6);
\end{tikzpicture}
\caption{\textbf{The two policies differ in whether they imagine the future at inference.}
(a) In the current-frame policy, the action tokens attend only to the current frame, as in Fast-WAM~\cite{yuan2026fastwam}; (b) in the imagined-future policy, they also attend to the imagined future, as in our main setting.
\emph{Mixed + inferred actions} adds action targets from a separate IDM for the video-only demonstrations.
Only the imagined-future policy matches its all-action model and needs no inferred actions (in-distribution track; \cref{sec:supp-design}).}
\label{fig:designs}
\end{figure*}
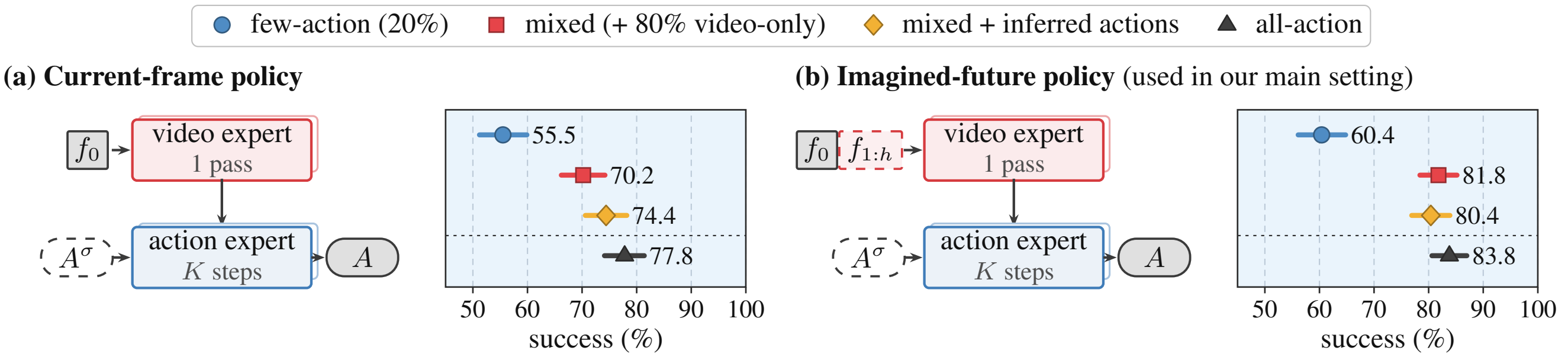

\noindent\textbf{Latent actions are not needed.}
The second family learns from video-only demonstrations through latent actions: a latent action model encodes the change between two frames without any action label.
For a fair comparison, we reproduce LAPA~\cite{ye2025lapa} and CLAM~\cite{liang2025clam} on our WAM with the same pretrained checkpoint, data and evaluation (\cref{sec:supp-ssil}).
LAPA first learns a discrete latent action, then pretrains the WAM on all demonstrations with these latent actions as targets, and finally fine-tunes it on the video-action demonstrations.
CLAM learns continuous latent actions from the frames of all demonstrations and a decoder that maps them to robot actions; the decoder trains on the video-action demonstrations.
Our reimplementation reproduces the outputs of the official code.
We decode actions for the video-only demonstrations and add them to the mixed model as action targets.
Both reimplementations end well below the mixed model, which trains on the videos directly (\cref{tab:breadth}): on this WAM, latent actions bring no gain.

\begin{table}[t]
\centering
\footnotesize
\setlength{\tabcolsep}{4pt}
\resizebox{\columnwidth}{!}{%
\begin{tabular}{@{}llc@{}}
\toprule
Model & Extra model & Success (\%) \\
\midrule
Few-action model & none & 60.4 \\
\hlrow Mixed model & none & \textbf{81.8} \\
All-action model & none & 83.8 \\
\midrule
\multicolumn{3}{@{}l}{\textit{Inferred actions}} \\
\;Separate model as IDM~\cite{baker2022vpt,jang2025dreamgen} & IDM & 80.4 \\
\;WAM itself as IDM & none & 78.2 \\
\midrule
\multicolumn{3}{@{}l}{\textit{Latent actions}} \\
\;LAPA~\cite{ye2025lapa} & latent action model & 70.8 \\
\;CLAM~\cite{liang2025clam} & latent action model + decoder & 72.0 \\
\bottomrule
\end{tabular}}
\caption{\textbf{On the same WAM, neither inferred nor latent actions outperforms the mixed model.}
Success rate (\%) on the in-distribution track (Track~1) with 20\% video-action demonstrations; \emph{extra model}: what is trained in addition to the WAM.
Inferred actions serve as action targets for $\dunl$ in the mixed model (\cref{sec:supp-labels}).
LAPA pretrains on latent actions, and CLAM decodes latent actions into targets for the mixed model (\cref{sec:supp-ssil}).
}
\label{tab:breadth}
\vspace{-9pt}%
\end{table}

\subsection{The result depends on imagining the future}
\label{sec:tests-fastwam}\label{sec:tests-future}\label{sec:tests-ablation}

The results above raise a question: which property of a WAM makes them possible?
We hypothesize that it is imagining the future: the action expert attends to a future that the video expert predicts, and video-only demonstrations train exactly this prediction.
To test the hypothesis, we compare our policy with one that imagines no future at inference (\cref{fig:designs}).
The \emph{imagined-future policy} is the one of \cref{sec:setup}: its action tokens attend to the current frame and to the imagined future.
The \emph{current-frame policy} follows Fast-WAM~\cite{yuan2026fastwam}: it learns to predict the future during training but imagines none at inference, because its action tokens attend to the current frame alone.
The two policies differ only in attention mask, and they behave differently in two respects.

\noindent\textbf{Only the imagined-future policy matches its all-action model.}
We first compare the mixed model of each policy with its all-action model.
The imagined-future policy matches its all-action model.
The current-frame policy stays well below its own: the videos still help it, but less than they help the imagined-future policy.
This gap does not come from a weaker design: with actions for every demonstration and equal training length, the two policies perform comparably~\cite{yuan2026fastwam}.
The two policies thus separate mainly when the video-only demonstrations enter training (\cref{sec:supp-design}).
In our setting, the match therefore needs the imagined future.

\noindent\textbf{Only the imagined-future policy needs no inferred actions.}
We then compare the mixed model of each policy with the one that adds inferred actions for the video-only demonstrations.
Inferred actions add nothing to the imagined-future policy, but they help the current-frame policy.
The difference follows from what each action expert sees.
With the imagined future, the action expert attends to future frames during training and learns to read actions from them, so an explicit IDM tells it nothing new (\cref{sec:result-idm}).
Without it, the action expert never sees a future, learns no IDM of its own and gains from an explicit one.
Videos thus replace actions only when the action tokens attend to the imagined future, as in every layer of our WAM (\cref{sec:supp-attention}).

\section{Mechanism: Future Prediction Needs More Videos, the Readout Needs Few Actions}
\label{sec:factors}\label{sec:factors-insight}

\begin{figure}[t]
\centering
\resizebox{\columnwidth}{!}{\parbox{\dimexpr\columnwidth+6.5pt\relax}{\centering\input{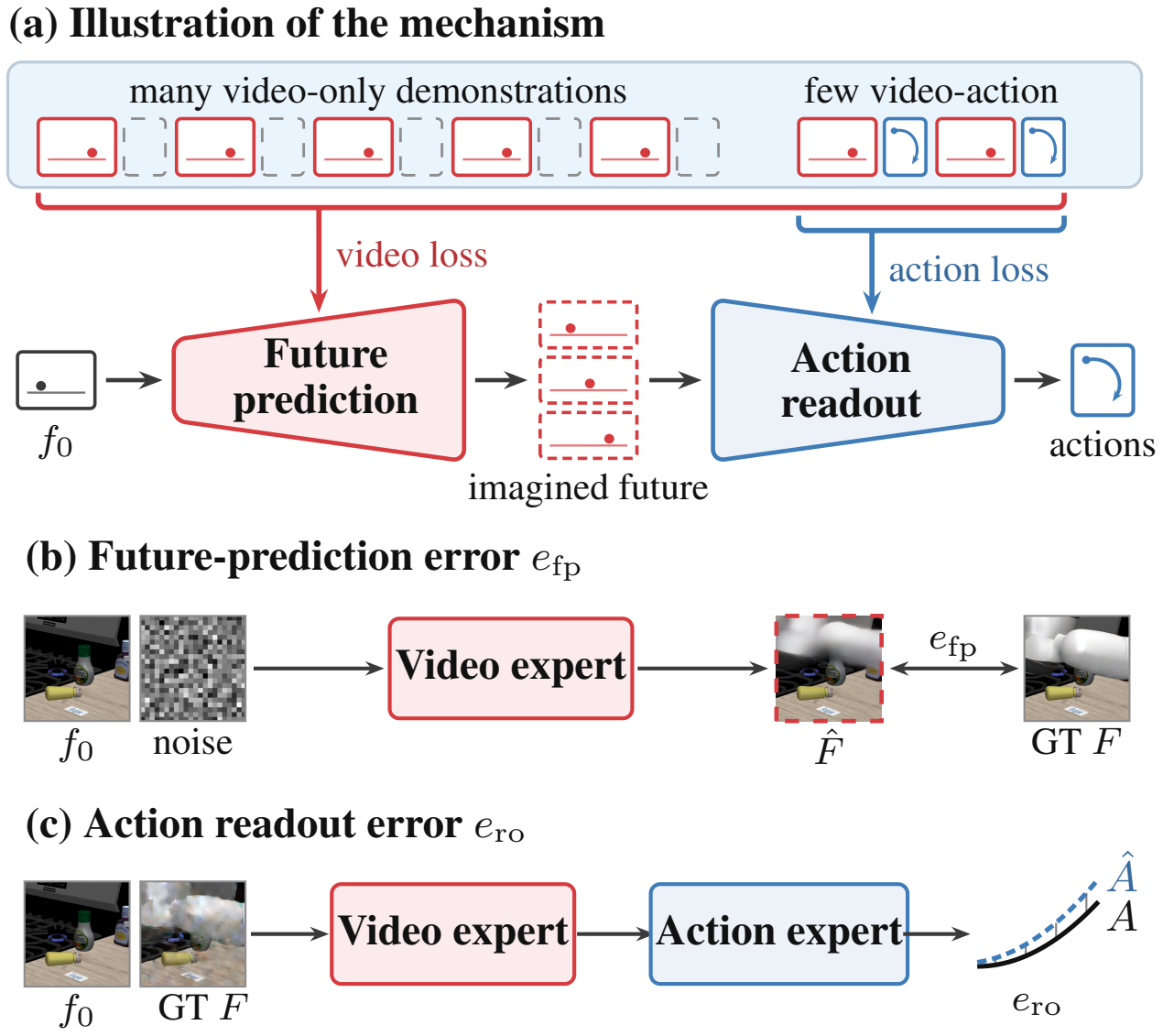}}}
\caption{\textbf{The two parts of the policy, their training data and their probes.}
(a) The video loss trains future prediction on every demonstration, and the action loss trains the action readout on the video-action demonstrations alone (icons as in \cref{fig:teaser}).
(b) Future-prediction probe: one pass from noise yields the estimate $\hat F$, compared with the GT future $F$ in latent space (\cref{eq:efp}).
(c) Action readout probe: the action expert reads the GT future at $\tau{=}0.25$ (\cref{eq:ero}).
Frames are decoded for display.}
\label{fig:mechanism}\label{fig:metrics}
\end{figure}

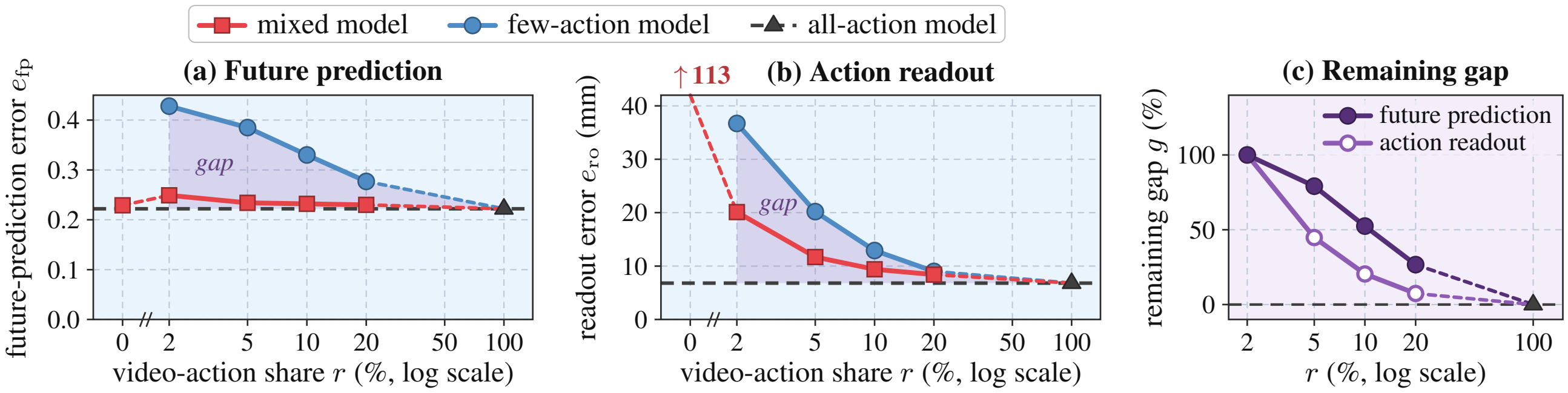
\begin{figure*}[t]
\centering
\definecolor{CGap}{HTML}{8E5BB5}\definecolor{CGapD}{HTML}{553078}\definecolor{CGapBg}{HTML}{F3EEF9}
\begin{tikzpicture}[font=\figfont]
\node[pleg,anchor=south] at (6.550,3.970) {\lgs{COurs,pline}{\mkS{COurs}{0.250}{0.000}}\hspace{3pt}mixed model\hspace{12pt}\lgs{CRef,pline}{\mkC{CRef}{0.250}{0.000}}\hspace{3pt}few-action model\hspace{12pt}\lgs{CFull,line width=1.1pt,dash pattern=on 4pt off 2.5pt}{\mkT{CFull}{0.250}{0.000}}\hspace{3pt}all-action model};
\fill[pbg] (1.050,0.950) rectangle (5.850,3.400);
\draw[pgrid] (1.050,0.950) -- (5.850,0.950);
\draw[pframe] (1.050,0.950) -- ++(-0.07,0); \node[anchor=east,ptick] at (0.980,0.950) {0.0};
\draw[pgrid] (1.050,1.494) -- (5.850,1.494);
\draw[pframe] (1.050,1.494) -- ++(-0.07,0); \node[anchor=east,ptick] at (0.980,1.494) {0.1};
\draw[pgrid] (1.050,2.039) -- (5.850,2.039);
\draw[pframe] (1.050,2.039) -- ++(-0.07,0); \node[anchor=east,ptick] at (0.980,2.039) {0.2};
\draw[pgrid] (1.050,2.583) -- (5.850,2.583);
\draw[pframe] (1.050,2.583) -- ++(-0.07,0); \node[anchor=east,ptick] at (0.980,2.583) {0.3};
\draw[pgrid] (1.050,3.128) -- (5.850,3.128);
\draw[pframe] (1.050,3.128) -- ++(-0.07,0); \node[anchor=east,ptick] at (0.980,3.128) {0.4};
\draw[pgrid] (1.879,0.950) -- (1.879,3.400);
\draw[pframe] (1.879,0.950) -- ++(0,-0.07); \node[anchor=north,ptick] at (1.879,0.880) {2};
\draw[pgrid] (2.735,0.950) -- (2.735,3.400);
\draw[pframe] (2.735,0.950) -- ++(0,-0.07); \node[anchor=north,ptick] at (2.735,0.880) {5};
\draw[pgrid] (3.383,0.950) -- (3.383,3.400);
\draw[pframe] (3.383,0.950) -- ++(0,-0.07); \node[anchor=north,ptick] at (3.383,0.880) {10};
\draw[pgrid] (4.031,0.950) -- (4.031,3.400);
\draw[pframe] (4.031,0.950) -- ++(0,-0.07); \node[anchor=north,ptick] at (4.031,0.880) {20};
\draw[pgrid] (4.888,0.950) -- (4.888,3.400);
\draw[pframe] (4.888,0.950) -- ++(0,-0.07); \node[anchor=north,ptick] at (4.888,0.880) {50};
\draw[pgrid] (5.535,0.950) -- (5.535,3.400);
\draw[pframe] (5.535,0.950) -- ++(0,-0.07); \node[anchor=north,ptick] at (5.535,0.880) {100};
\draw[pgrid] (1.370,0.950) -- (1.370,3.400);
\draw[pframe] (1.370,0.950) -- ++(0,-0.07); \node[anchor=north,ptick] at (1.370,0.880) {0};
\node[anchor=north,text=CInk,inner sep=1pt] at (3.450,0.530) {video-action share $r$ (\%, log scale)};
\node[anchor=south,rotate=90,text=CInk,inner sep=1pt] at (0.430,2.175) {future-prediction error $e_{\mathrm{fp}}$};
\node[anchor=south,font=\fighdr,text=CInk,inner sep=1pt] at (3.450,3.460) {(a) Future prediction};
\fill[CGap,opacity=0.20] (1.879,3.280) -- (2.735,3.046) -- (3.383,2.747) -- (4.031,2.458) -- (5.535,2.159) -- (1.879,2.159) -- cycle;
\node[text=CGap!70!black,font=\figfontS\itshape,inner sep=1pt] at (2.375,2.611) {gap};
\draw[CFull,line width=1.1pt,dash pattern=on 4pt off 2.5pt] (1.050,2.159) -- (5.850,2.159);
\draw[CRef,pline] (1.879,3.280) -- (2.735,3.046) -- (3.383,2.747) -- (4.031,2.458);
\draw[CRef,line width=1.1pt,dash pattern=on 2.2pt off 1.8pt,line cap=round] (4.031,2.458) -- (5.535,2.159);
\draw[COurs,line width=1.1pt,dash pattern=on 2.2pt off 1.8pt,line cap=round] (1.370,2.197) -- (1.879,2.306);
\draw[COurs,pline] (1.879,2.306) -- (2.735,2.224) -- (3.383,2.213) -- (4.031,2.202);
\draw[COurs,line width=1.1pt,dash pattern=on 2.2pt off 1.8pt,line cap=round] (4.031,2.202) -- (5.535,2.159);
\mkC{CRef}{1.879}{3.280}
\mkC{CRef}{2.735}{3.046}
\mkC{CRef}{3.383}{2.747}
\mkC{CRef}{4.031}{2.458}
\mkS{COurs}{1.879}{2.306}
\mkS{COurs}{2.735}{2.224}
\mkS{COurs}{3.383}{2.213}
\mkS{COurs}{4.031}{2.202}
\mkS{COurs}{1.370}{2.197}
\mkT{CFull}{5.535}{2.159}
\fill[white] (1.589,0.900) rectangle (1.659,1.000);
\draw[PFrame,line width=0.5pt] (1.559,0.870) -- (1.619,1.030);
\draw[PFrame,line width=0.5pt] (1.629,0.870) -- (1.689,1.030);
\draw[pframe] (1.050,0.950) rectangle (5.850,3.400);
\fill[pbg] (7.250,0.950) rectangle (12.050,3.400);
\draw[pgrid] (7.250,0.950) -- (12.050,0.950);
\draw[pframe] (7.250,0.950) -- ++(-0.07,0); \node[anchor=east,ptick] at (7.180,0.950) {0};
\draw[pgrid] (7.250,1.533) -- (12.050,1.533);
\draw[pframe] (7.250,1.533) -- ++(-0.07,0); \node[anchor=east,ptick] at (7.180,1.533) {10};
\draw[pgrid] (7.250,2.117) -- (12.050,2.117);
\draw[pframe] (7.250,2.117) -- ++(-0.07,0); \node[anchor=east,ptick] at (7.180,2.117) {20};
\draw[pgrid] (7.250,2.700) -- (12.050,2.700);
\draw[pframe] (7.250,2.700) -- ++(-0.07,0); \node[anchor=east,ptick] at (7.180,2.700) {30};
\draw[pgrid] (7.250,3.283) -- (12.050,3.283);
\draw[pframe] (7.250,3.283) -- ++(-0.07,0); \node[anchor=east,ptick] at (7.180,3.283) {40};
\draw[pgrid] (8.079,0.950) -- (8.079,3.400);
\draw[pframe] (8.079,0.950) -- ++(0,-0.07); \node[anchor=north,ptick] at (8.079,0.880) {2};
\draw[pgrid] (8.935,0.950) -- (8.935,3.400);
\draw[pframe] (8.935,0.950) -- ++(0,-0.07); \node[anchor=north,ptick] at (8.935,0.880) {5};
\draw[pgrid] (9.583,0.950) -- (9.583,3.400);
\draw[pframe] (9.583,0.950) -- ++(0,-0.07); \node[anchor=north,ptick] at (9.583,0.880) {10};
\draw[pgrid] (10.231,0.950) -- (10.231,3.400);
\draw[pframe] (10.231,0.950) -- ++(0,-0.07); \node[anchor=north,ptick] at (10.231,0.880) {20};
\draw[pgrid] (11.088,0.950) -- (11.088,3.400);
\draw[pframe] (11.088,0.950) -- ++(0,-0.07); \node[anchor=north,ptick] at (11.088,0.880) {50};
\draw[pgrid] (11.735,0.950) -- (11.735,3.400);
\draw[pframe] (11.735,0.950) -- ++(0,-0.07); \node[anchor=north,ptick] at (11.735,0.880) {100};
\draw[pgrid] (7.570,0.950) -- (7.570,3.400);
\draw[pframe] (7.570,0.950) -- ++(0,-0.07); \node[anchor=north,ptick] at (7.570,0.880) {0};
\node[anchor=north,text=CInk,inner sep=1pt] at (9.650,0.530) {video-action share $r$ (\%, log scale)};
\node[anchor=south,rotate=90,text=CInk,inner sep=1pt] at (6.630,2.175) {readout error $e_{\mathrm{ro}}$ (mm)};
\node[anchor=south,font=\fighdr,text=CInk,inner sep=1pt] at (9.650,3.460) {(b) Action readout};
\fill[CGap,opacity=0.20] (8.079,3.091) -- (8.935,2.128) -- (9.583,1.703) -- (10.231,1.475) -- (11.735,1.347) -- (8.079,1.347) -- cycle;
\node[text=CGap!70!black,font=\figfontS\itshape,inner sep=1pt] at (8.532,2.175) {gap};
\draw[CFull,line width=1.1pt,dash pattern=on 4pt off 2.5pt] (7.250,1.347) -- (12.050,1.347);
\draw[CRef,pline] (8.079,3.091) -- (8.935,2.128) -- (9.583,1.703) -- (10.231,1.475);
\draw[CRef,line width=1.1pt,dash pattern=on 2.2pt off 1.8pt,line cap=round] (10.231,1.475) -- (11.735,1.347);
\draw[COurs,line width=1.1pt,dash pattern=on 2.2pt off 1.8pt,line cap=round] (7.570,3.400) -- (8.079,2.123);
\draw[COurs,pline] (8.079,2.123) -- (8.935,1.632) -- (9.583,1.498) -- (10.231,1.440);
\draw[COurs,line width=1.1pt,dash pattern=on 2.2pt off 1.8pt,line cap=round] (10.231,1.440) -- (11.735,1.347);
\mkC{CRef}{8.079}{3.091}
\mkC{CRef}{8.935}{2.128}
\mkC{CRef}{9.583}{1.703}
\mkC{CRef}{10.231}{1.475}
\mkS{COurs}{8.079}{2.123}
\mkS{COurs}{8.935}{1.632}
\mkS{COurs}{9.583}{1.498}
\mkS{COurs}{10.231}{1.440}
\node[anchor=south west,text=COurs!80!black,font=\figfontS\bfseries,inner sep=1pt] at (7.350,3.430) {$\uparrow$\,113};
\mkT{CFull}{11.735}{1.347}
\fill[white] (7.789,0.900) rectangle (7.859,1.000);
\draw[PFrame,line width=0.5pt] (7.759,0.870) -- (7.819,1.030);
\draw[PFrame,line width=0.5pt] (7.829,0.870) -- (7.889,1.030);
\draw[pframe] (7.250,0.950) rectangle (12.050,3.400);
\fill[CGapBg] (13.450,0.950) rectangle (17.100,3.400);
\draw[pgrid] (13.450,1.113) -- (17.100,1.113);
\draw[pframe] (13.450,1.113) -- ++(-0.07,0); \node[anchor=east,ptick] at (13.380,1.113) {0};
\draw[pgrid] (13.450,1.930) -- (17.100,1.930);
\draw[pframe] (13.450,1.930) -- ++(-0.07,0); \node[anchor=east,ptick] at (13.380,1.930) {50};
\draw[pgrid] (13.450,2.747) -- (17.100,2.747);
\draw[pframe] (13.450,2.747) -- ++(-0.07,0); \node[anchor=east,ptick] at (13.380,2.747) {100};
\draw[pgrid] (13.653,0.950) -- (13.653,3.400);
\draw[pframe] (13.653,0.950) -- ++(0,-0.07); \node[anchor=north,ptick] at (13.653,0.880) {2};
\draw[pgrid] (14.385,0.950) -- (14.385,3.400);
\draw[pframe] (14.385,0.950) -- ++(0,-0.07); \node[anchor=north,ptick] at (14.385,0.880) {5};
\draw[pgrid] (14.938,0.950) -- (14.938,3.400);
\draw[pframe] (14.938,0.950) -- ++(0,-0.07); \node[anchor=north,ptick] at (14.938,0.880) {10};
\draw[pgrid] (15.492,0.950) -- (15.492,3.400);
\draw[pframe] (15.492,0.950) -- ++(0,-0.07); \node[anchor=north,ptick] at (15.492,0.880) {20};
\draw[pgrid] (16.776,0.950) -- (16.776,3.400);
\draw[pframe] (16.776,0.950) -- ++(0,-0.07); \node[anchor=north,ptick] at (16.776,0.880) {100};
\node[anchor=north,text=CInk,inner sep=1pt] at (15.275,0.530) {$r$ (\%, log scale)};
\node[anchor=south,rotate=90,text=CInk,inner sep=1pt] at (12.830,2.175) {remaining gap $g$ (\%)};
\node[anchor=south,font=\fighdr,text=CInk,inner sep=1pt] at (15.275,3.460) {(c) Remaining gap};
\draw[CFull,line width=0.8pt,dash pattern=on 4pt off 2.5pt] (13.450,1.113) -- (17.100,1.113);
\draw[CGapD,pline] (13.653,2.747) -- (14.385,2.406) -- (14.938,1.970) -- (15.492,1.549);
\draw[CGapD,line width=1.1pt,dash pattern=on 2.2pt off 1.8pt,line cap=round] (15.492,1.549) -- (16.776,1.113);
\draw[CGap,pline] (13.653,2.747) -- (14.385,1.845) -- (14.938,1.447) -- (15.492,1.234);
\draw[CGap,line width=1.1pt,dash pattern=on 2.2pt off 1.8pt,line cap=round] (15.492,1.234) -- (16.776,1.113);
\mkCo{CGap}{14.385}{1.845}
\mkCo{CGap}{14.938}{1.447}
\mkCo{CGap}{15.492}{1.234}
\mkC{CGapD}{13.653}{2.747}
\mkC{CGapD}{14.385}{2.406}
\mkC{CGapD}{14.938}{1.970}
\mkC{CGapD}{15.492}{1.549}
\mkT{CFull}{16.776}{1.113}
\node[anchor=north east,font=\figfontS,text=CInk,inner sep=1.5pt,align=left,fill=CGapBg,fill opacity=0.85,text opacity=1] at (17.040,3.350) {\lgs{CGapD,pline}{\mkC{CGapD}{0.250}{0.000}}\hspace{2pt}future prediction\\[-1pt]\lgs{CGap,pline}{\mkCo{CGap}{0.250}{0.000}}\hspace{2pt}action readout};
\draw[pframe] (13.450,0.950) rectangle (17.100,3.400);
\end{tikzpicture}
\caption{\textbf{Future prediction needs more videos, whereas the action readout needs few actions.}
(a) Future-prediction error and (b) readout error on 128 held-out windows, for the models of \cref{fig:main}a.
(c) Remaining gap of the few-action model (\cref{eq:gap}): its gap to the all-action level, shaded in (a) and (b), as a percentage of the size of this gap at 2\%.}
\label{fig:factorshare}
\end{figure*}

\Cref{sec:result} showed that a WAM can replace most actions with videos.
Interestingly, for most demonstrations the model never sees an action and only learns how the video changes, yet its policy outputs the right actions.
This raises a question: what mechanism lets a policy act in scenes that it has only watched?
Our explanation starts from the two parts of the policy (\cref{fig:mechanism}a).
In \emph{future prediction}, the video expert maps the current frame and the conditioning to the imagined future, and the video loss trains it on every demonstration.
In the \emph{action readout}, the action expert infers the actions from the imagined future, and the action loss trains it on the video-action demonstrations.
\looseness=-1 %

We hypothesize that the two parts need different amounts of data: the readout generalizes to new scenes from few video-action demonstrations, whereas future prediction stays accurate only in its training scenes until it has seen many videos, with or without actions.
A few-action model then fails in new scenes because its future prediction fails, and video-only demonstrations repair exactly that.

\subsection{Two probes}
\label{sec:factors-probes}

To test this hypothesis, we must measure each part on its own, which the success rate cannot do: an episode fails when either part fails.
We therefore take the ground-truth (GT) future $F$ of a demonstration as the quantity between the two parts and define one probe on each side of it (\cref{fig:mechanism}b,c).
The first compares the imagined future with the GT future; the second gives the GT future to the action expert and compares its actions with the GT actions.
Both run the model on a set $\mathcal{W}$ of demonstration windows $w=(f_0,F,c,A)$ (\cref{sec:setup}), with the same noise $\varepsilon_F,\varepsilon_A$ for every model.

\noindent\textbf{Future-prediction error.}
This error tells whether the imagined future is accurate.
The video expert receives what it receives at test time: $f_0$, $c$ and pure noise in place of the future ($\tau{=}1$).
Its velocity target at this level is $\varepsilon_F-F$, so one pass yields an estimate of the future:
\begin{equation}
\hat F=\varepsilon_F-u_\theta(f_0,\varepsilon_F,1;c).
\label{eq:fhat}
\end{equation}
The future-prediction error is the squared error of this estimate against the GT future in the latent space of the video autoencoder, relative to that of the current frame copied into the future, $\bar f_0=(f_0,\dots,f_0)$:
\begin{equation}
e_{\mathrm{fp}}=\frac{\sum_{w\in\mathcal{W}}\|\hat F-F\|^2}{\sum_{w\in\mathcal{W}}\|\bar f_0-F\|^2}.
\label{eq:efp}
\end{equation}
A model that predicts no change has $e_{\mathrm{fp}}=1$.
$\hat F$ estimates the mean of the possible futures (\cref{sec:supp-factors-tau}), so $e_{\mathrm{fp}}$ cannot reach zero; the all-action model is the reference.

\noindent\textbf{Action readout error.}
This error tells whether the action expert reads out the right actions from a future that is already accurate.
Let $\pi_\psi(\Phi,c)$ be the chunk that the action expert denoises in $K$ steps from $\varepsilon_A$, given video features $\Phi$ and $c$.
At test time, $\Phi$ is the imagined future $\Phi_\theta(f_0,\varepsilon_F,1;c)$.
The probe replaces it by the features of the GT future at a small noise level, $F^\tau=(1-\tau)F+\tau\varepsilon_F$ with $\tau{=}0.25$ (\cref{sec:supp-factors-tau}):
\begin{equation}
\hat A=(\hat a_0,\dots,\hat a_{h-1})=\pi_\psi\big(\Phi_\theta(f_0,F^{\tau},\tau;c),\,c\big).
\label{eq:ahat}
\end{equation}
The action readout error, or readout error for short, is the mean distance between the predicted and the GT end-effector positions, where $\mathrm{pos}(a)\in\mathbb{R}^3$ is the position part of an action and the error is reported in mm:
\begin{equation}
e_{\mathrm{ro}}=\frac{1}{|\mathcal{W}|}\sum_{w\in\mathcal{W}}\frac{1}{h}\sum_{t=0}^{h-1}\big\|\mathrm{pos}(\hat a_t)-\mathrm{pos}(a_t)\big\|_2.
\label{eq:ero}
\end{equation}

\subsection{What each kind of data improves}
\label{sec:factors-amount}\label{sec:factors-data}\label{sec:factors-gaps}

\Cref{fig:factorshare} applies both probes to the models of \cref{fig:main}a on held-out demonstrations.

\noindent\textbf{Future prediction needs more videos.}
The few-action model sees only a share of the videos, and its future-prediction error stays above the all-action level even at 20\% (\cref{fig:factorshare}a, blue).
On its own training windows this error is low (\cref{tab:supp-share}), so future prediction overfits to the scenes it has seen.
The mixed model sees every video, and its error is at or near the all-action level at every share (red), even at 0\%, where it never trains on actions.
Future prediction thus depends on the videos a model sees, not on their actions.

\noindent\textbf{The action readout needs few actions.}
Without actions the readout fails: at 0\%, its error is off the scale (\cref{fig:factorshare}b).
But few suffice: the readout error of the few-action model falls by a factor of four from 2\% to 20\% and ends near the all-action level (blue).
At 20\%, the mixed model has the same readout error (\cref{tab:supp-share}), and a lower one below 20\%.

\noindent\textbf{The readout gap closes faster.}
The two errors have different units, so \cref{fig:factorshare}c compares them through the \emph{remaining gap} of the few-action model.
With $e_r$ its error at share $r$ and $e_{\mathrm{all}}$ that of the all-action model,
\begin{equation}
g(r)=\frac{e_r-e_{\mathrm{all}}}{e_{2\%}-e_{\mathrm{all}}},
\label{eq:gap}
\end{equation}
is the gap to the all-action level (shaded in \cref{fig:factorshare}a,b) relative to its size at 2\%: $g$ starts at 100\% and is 0 at the all-action level.
At 20\%, the readout gap has almost closed, whereas a quarter of the future-prediction gap remains.

\noindent\textbf{Success follows the two parts.}
At 20\%, the few-action and the mixed model have the same readout error but different future-prediction errors, so the gain from the videos points to future prediction.
This gain is largest in the test scenes farthest from the video-action demonstrations (\cref{fig:coverage}).
The mixed model falls behind the all-action model only below 10\%, where its readout error rises (\cref{fig:main}a).

\subsection{Causal tests: future prediction sets the ceiling}
\label{sec:factors-causal}

\begin{figure}[t]
\centering
\resizebox{\columnwidth}{!}{\begin{tikzpicture}[font=\figfont,
  flow/.style={-{Stealth[length=4.5pt]},line width=0.9pt,draw=CInkTwo},
  lab/.style={text=CInk,inner sep=1pt,font=\figfontS},
  part/.style={text=CInk,align=center,font=\figfontS\bfseries,inner sep=0pt},
  num/.style={text=CInk,font=\figfont\bfseries,inner sep=1pt}]
\newcommand{\cframe}[6]{%
  \draw[fill=white,draw=#5,line width=0.7pt,rounded corners=1pt] ({#1},{#2}) rectangle ({#1+#3},{#2+#4});
  \draw[draw=#5!70,line width=0.45pt] ({#1+0.06},{#2+0.28*#4}) -- ({#1+#3-0.06},{#2+0.28*#4});
  \fill[#5] ({#1+#6},{#2+0.28*#4+0.05}) circle (0.034);}
\newcommand{\caction}[2]{%
  \draw[fill=white,draw=CAct,line width=0.7pt,rounded corners=1pt] ({#1},{#2}) rectangle ({#1+0.28},{#2+0.38});
  \fill[CAct] ({#1+0.065},{#2+0.30}) circle (0.022);
  \draw[-{Stealth[length=1.8pt]},CAct,line width=0.55pt] ({#1+0.065},{#2+0.30}) .. controls ({#1+0.20},{#2+0.33}) and ({#1+0.25},{#2+0.19}) .. ({#1+0.185},{#2+0.07});}
\newcommand{\miniV}[3]{\draw[draw=CVid,fill=#3,line width=0.8pt,rounded corners=1.5pt] ({#1-0.29},{#2-0.11}) -- ({#1-0.29},{#2+0.11}) -- ({#1+0.29},{#2+0.21}) -- ({#1+0.29},{#2-0.21}) -- cycle;}
\newcommand{\miniA}[3]{\draw[draw=CAct,fill=#3,line width=0.8pt,rounded corners=1.5pt] ({#1-0.29},{#2-0.21}) -- ({#1-0.29},{#2+0.21}) -- ({#1+0.29},{#2+0.11}) -- ({#1+0.29},{#2-0.11}) -- cycle;}
\newcommand{\pair}[5]{\miniV{#1-0.33}{#2}{#3}\miniA{#1+0.33}{#2}{#4}\node[num,anchor=west] at ({#1+0.72},{#2}) {#5};}
\newcommand{\sbar}[4]{%
  \node[lab,anchor=east] at (6.52,{#1}) {#2};
  \fill[black!7] (6.60,{#1-0.10}) rectangle (7.62,{#1+0.10});
  \fill[#4] (6.60,{#1-0.10}) rectangle ({6.60+1.02*#3/100},{#1+0.10});
  \node[num,anchor=west] at (7.66,{#1}) {#3};}
\newcommand{\stepmark}[4]{\node[circle,draw=#3,fill=white,line width=0.6pt,inner sep=0.7pt,font=\scriptsize\bfseries,text=#3!80!black] at (#1,#2) {#4};}
\newcommand{\lockicon}[2]{%
  \draw[CInkTwo,line width=0.7pt] ({#1-0.045},{#2+0.10}) -- ({#1-0.045},{#2+0.15}) arc (180:0:0.045) -- ({#1+0.045},{#2+0.10});
  \fill[CInkTwo,rounded corners=0.6pt] ({#1-0.08},{#2-0.02}) rectangle ({#1+0.08},{#2+0.10});}
\node[phdr] at (0,3.74) {(a) Videos first, then few actions};
\cframe{0.06}{2.86}{0.50}{0.36}{CVid}{0.30}\cframe{0.15}{2.77}{0.50}{0.36}{CVid}{0.30}\cframe{0.24}{2.68}{0.50}{0.36}{CVid}{0.30}
\node[lab,anchor=north] at (0.40,2.62) {all videos};
\draw[-{Stealth[length=4.5pt]},CVid,line width=1.0pt] (0.84,2.90) -- (1.22,2.90);
\stepmark{1.01}{3.12}{CVid}{1}
\draw[draw=CVid,fill=CVid!45,line width=0.9pt,rounded corners=2pt] (1.28,2.66) -- (1.28,3.14) -- (2.48,3.34) -- (2.48,2.46) -- cycle;
\node[part] at (1.88,2.90) {video\\[-2pt]expert};
\draw[flow] (2.55,2.90) -- (2.92,2.90);
\lockicon{2.735}{3.03}
\draw[draw=CAct,fill=CAct!12,line width=0.9pt,rounded corners=2pt] (2.98,2.46) -- (2.98,3.34) -- (4.18,3.14) -- (4.18,2.66) -- cycle;
\node[part] at (3.58,2.90) {action\\[-2pt]expert};
\caction{3.24}{1.96}\caction{3.58}{1.96}
\node[lab,anchor=west] at (3.93,2.15) {few actions};
\draw[-{Stealth[length=4.5pt]},CAct,line width=1.0pt] (3.55,2.36) -- (3.55,2.545);
\stepmark{3.02}{2.17}{CAct}{2}
\sbar{3.28}{few-action model}{60.4}{CRef}
\sbar{2.98}{this pair}{79.4}{black!55}
\sbar{2.68}{mixed model}{81.8}{COurs}
\node[phdr] at (0,1.72) {(b) Exchanging the experts};
\node[lab,anchor=east,text=black!65] at (8.2,1.72) {open-loop error (mm), lower is better};
\node[lab,anchor=south] at (4.35,1.20) {weak action expert};
\node[lab,anchor=south] at (6.95,1.20) {strong action expert};
\node[lab,anchor=west] at (0.02,0.84) {weak video expert};
\node[lab,anchor=west] at (0.02,0.24) {strong video expert};
\draw[PGrid,line width=0.5pt] (0.0,1.18) -- (8.2,1.18);
\draw[PGrid,line width=0.5pt] (0.0,0.54) -- (8.2,0.54);
\pair{3.95}{0.84}{CVid!10}{CAct!12}{28.7}
\pair{6.55}{0.84}{CVid!10}{CAct!45}{30.2}
\pair{3.95}{0.24}{CVid!45}{CAct!12}{15.0}
\pair{6.55}{0.24}{CVid!45}{CAct!45}{11.9}
\end{tikzpicture}}
\caption{\textbf{Future prediction sets the ceiling.}
(a) A video expert trains on all videos without actions (1) and is frozen; an action expert then trains on it with few actions (2), for as many steps as the mixed model. Success rate (\%) on Track~1 at 20\%.
(b) The experts of the few-action model (weak) and of the all-action model (strong), exchanged: open-loop error on windows of the video-only demonstrations (full color: strong; pale: weak).}
\label{fig:ceiling}
\end{figure}
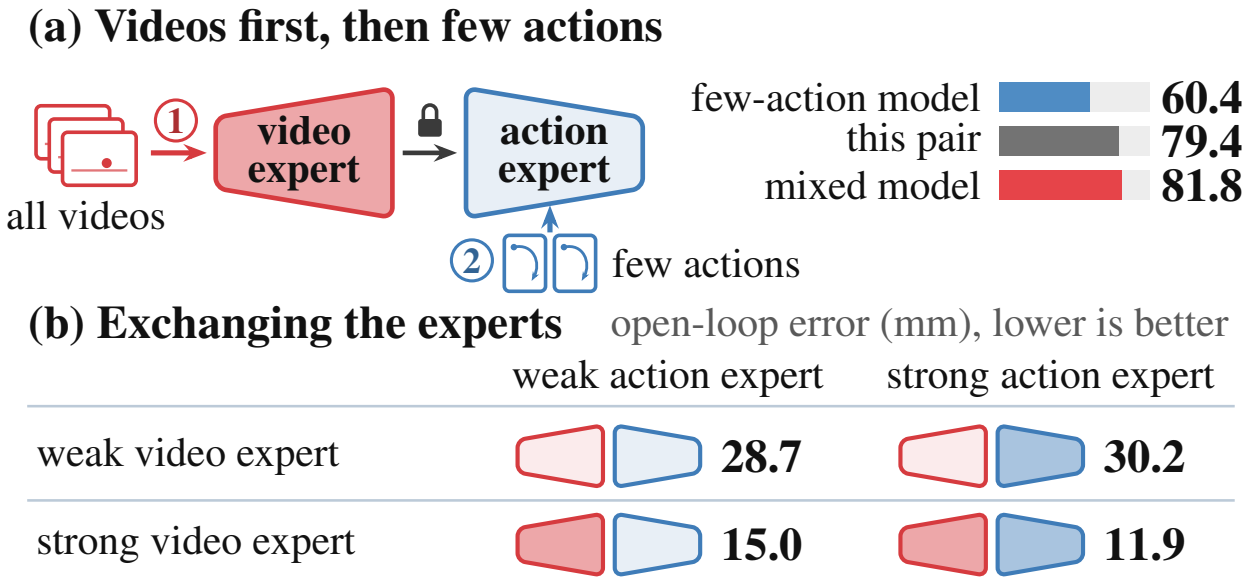

The probes are correlational, so we intervene on each part in two tests (\cref{fig:ceiling}).
An expert is \emph{strong} if it trained on all demonstrations and \emph{weak} if it trained on few: videos for a video expert, actions for an action expert.

\noindent\textbf{Videos first, then few actions.}
If future prediction is the part that needs data, a video expert trained on videos alone should need only few actions afterwards.
We train a video expert on all videos without any action, freeze it and train an action expert on it with few actions (\cref{fig:ceiling}a).
This pair of a strong video expert and a weak action expert far exceeds the few-action model and comes close to the mixed model.

\noindent\textbf{Exchanging the experts.}
We then exchange the experts of two trained models: the few-action model, whose experts are weak, and the all-action model, whose experts are strong (\cref{fig:ceiling}b).
We measure the open-loop error, the action error of the whole policy (\cref{sec:supp-probe}), on demonstrations that only the strong model trained on.
The error follows the video expert.
With the weak video expert, the strong action expert errs as much as the weak one, although it trained on the actions of these very demonstrations.
With the strong video expert, the weak action expert comes close to the strong one.
A strong action expert thus cannot make up for a weak video expert.
The video expert of the mixed model, which saw all videos and few actions, lowers the error in the same way with every action expert (\cref{tab:dv-swap}).

\section{Collection Rule: Videos First, Actions Only Where Needed}
\label{sec:collect}\label{sec:design}

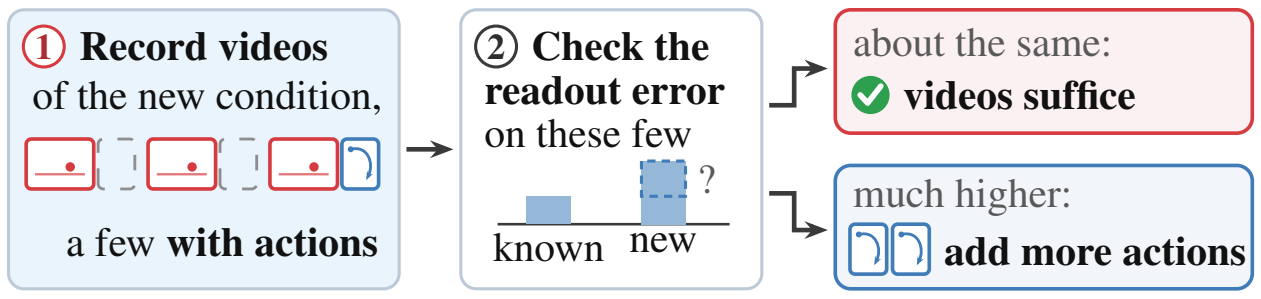
\begin{figure}[t]
\centering
\resizebox{\columnwidth}{!}{\begin{tikzpicture}[font=\figfont,
  flow/.style={-{Stealth[length=4.5pt]},line width=0.9pt,draw=CInkTwo},
  lab/.style={text=CInk,inner sep=1pt,font=\figfontS},
  hd/.style={text=CInk,inner sep=1pt,font=\figfontS\bfseries},
  tray/.style={fill=PBg,draw=PGrid,line width=0.6pt,rounded corners=3pt}]
\definecolor{CGood}{HTML}{2E9E4F}
\newcommand{\rframe}[2]{%
  \draw[fill=white,draw=CVid,line width=0.7pt,rounded corners=1pt] ({#1},{#2}) rectangle ({#1+0.46},{#2+0.34});
  \draw[draw=CVid!70,line width=0.45pt] ({#1+0.06},{#2+0.10}) -- ({#1+0.40},{#2+0.10});
  \fill[CVid] ({#1+0.30},{#2+0.15}) circle (0.032);}
\newcommand{\rnoact}[2]{\draw[draw=CGray,dashed,line width=0.55pt,rounded corners=1pt] ({#1},{#2}) rectangle ({#1+0.25},{#2+0.34});}
\newcommand{\raction}[2]{%
  \draw[fill=white,draw=CAct,line width=0.7pt,rounded corners=1pt] ({#1},{#2}) rectangle ({#1+0.25},{#2+0.34});
  \fill[CAct] ({#1+0.06},{#2+0.27}) circle (0.02);
  \draw[-{Stealth[length=1.7pt]},CAct,line width=0.55pt] ({#1+0.06},{#2+0.27}) .. controls ({#1+0.18},{#2+0.30}) and ({#1+0.22},{#2+0.17}) .. ({#1+0.165},{#2+0.06});}
\newcommand{\rstep}[4]{\node[circle,draw=#3,fill=white,line width=0.6pt,inner sep=0.7pt,font=\scriptsize\bfseries,text=#3!80!black] at (#1,#2) {#4};}
\draw[tray] (0.0,0.30) rectangle (2.66,2.20);
\rstep{0.24}{1.95}{CVid}{1}
\node[hd,anchor=west] at (0.44,1.95) {Record videos};
\node[lab,anchor=west] at (0.12,1.60) {of the new condition,};
\rframe{0.12}{0.98}\rnoact{0.61}{0.98}
\rframe{0.95}{0.98}\rnoact{1.44}{0.98}
\rframe{1.78}{0.98}\raction{2.27}{0.98}
\node[lab,anchor=east] at (2.56,0.62) {a few \textbf{with actions}};
\draw[flow] (2.71,1.25) -- (3.03,1.25);
\begin{scope}[xshift=0.11cm]
\draw[fill=white,draw=PGrid,line width=0.6pt,rounded corners=3pt] (2.97,0.30) rectangle (5.02,2.20);
\rstep{3.21}{1.95}{CInkTwo}{2}
\node[hd,anchor=west] at (3.41,1.95) {Check the};
\node[hd,anchor=west] at (3.09,1.65) {readout error};
\node[lab,anchor=west] at (3.09,1.36) {on these few};
\draw[CInkTwo,line width=0.5pt] (3.22,0.74) -- (4.80,0.74);
\fill[CAct!55] (3.42,0.74) rectangle (3.72,0.93);
\fill[CAct!55] (4.20,0.74) rectangle (4.50,1.17);
\draw[CAct,line width=0.6pt,dash pattern=on 1.6pt off 1.2pt] (4.20,1.17) rectangle (4.50,0.93);
\node[lab,anchor=north] at (3.57,0.72) {known};
\node[lab,anchor=north] at (4.35,0.72) {new};
\node[lab,anchor=west,text=black!65] at (4.54,1.05) {?};
\draw[flow] (5.07,1.55) -- (5.24,1.55) -- (5.24,1.80) -- (5.47,1.80);
\draw[flow] (5.07,0.95) -- (5.24,0.95) -- (5.24,0.70) -- (5.47,0.70);
\draw[draw=CVid,fill=CVid!7,line width=0.7pt,rounded corners=3pt] (5.52,1.36) rectangle (8.36,2.20);
\node[lab,anchor=west,text=black!65] at (5.60,1.98) {about the same:};
\fill[CGood] (5.76,1.62) circle (0.13);
\draw[white,line width=1.1pt,line cap=round,line join=round] (5.69,1.62) -- (5.74,1.565) -- (5.83,1.68);
\node[hd,anchor=west] at (5.94,1.62) {videos suffice};
\draw[draw=CAct,fill=CAct!7,line width=0.7pt,rounded corners=3pt] (5.52,0.30) rectangle (8.36,1.14);
\node[lab,anchor=west,text=black!65] at (5.60,0.92) {much higher:};
\raction{5.62}{0.40}\raction{5.91}{0.40}
\node[hd,anchor=west] at (6.22,0.56) {add more actions};
\end{scope}
\end{tikzpicture}}
\caption{\textbf{The collection rule for a new condition.}
The readout error of the deployed model is measured on the few video-action demonstrations and compared with its error on known demonstrations.}
\label{fig:rule}
\end{figure}

\Cref{sec:factors} showed that the two parts of the policy need different data: future prediction needs many videos, whereas the action readout needs few actions.
This matters in practice: a deployed model keeps meeting new conditions, such as new layouts, new objects or a new room, and collecting video-action demonstrations of each by teleoperation is costly.
The mechanism suggests a rule of thumb that asks for actions only where they are needed (\cref{fig:rule}).
The first step follows from future prediction, which has to see the new condition: record video-only demonstrations of it and a few video-action demonstrations.
The second step follows from the readout, which may stay accurate without new actions: measure the readout error on these few.
If it is about as low as on known ones, the videos suffice; if it is much higher, record more video-action demonstrations.
The experiments below support the two steps in turn.

\begin{figure}[t]
\centering
\resizebox{\columnwidth}{!}{\input{figs/v6_stepsfig}}
\caption{\textbf{Continual learning: one model extends to new conditions.}
Dots are demonstrations (filled: video-action; open: video-only); each dashed outline encloses what the model has trained on after a step.
Bottom: a scene of the fruit task per stage.}
\label{fig:steps}
\vspace{8pt}
{\footnotesize
\setlength{\tabcolsep}{3.4pt}
\begin{tabularx}{\columnwidth}{@{}l*{4}{>{\centering\arraybackslash}X}@{}}
\toprule
& Step 1: & Step 2: & Step 3: & Track~1 \\[-1pt]
New video-only & new & + unseen & + new & after \\[-1pt]
demonstrations & layouts & objects & room & step 3 \\
\midrule
\oscStepsRows
\bottomrule
\end{tabularx}}
\captionof{table}{\textbf{Continual learning with video-only demonstrations.}
Success rate (\%) right after each step, on test layouts that no video shows, and on Track~1 after the third.
Each step trains for 1,500 steps on the new videos and a replay of the earlier data, without new actions; the control trains as long on the old data.}
\label{tab:steps}
\end{figure}

\subsection{Step 1: videos extend a model to new conditions}
\label{sec:collect-videos}\label{sec:result-sources}

\noindent\textbf{Continual learning.}
We extend the 20\% mixed model in three steps, as a deployed model would meet them: new layouts, unseen object categories and a new room with these objects (\cref{fig:steps}).
Each step adds 100 video-only demonstrations per task of the new condition and replays the earlier data; no step adds an action.
A control trains equally long on the earlier data alone, so a gain over it comes from the new videos and not from longer training.
On test layouts that no video shows, success rises at every step over a control without the videos, most in the new room, and it does not fall on Track~1 or on the scenes of the earlier steps (\cref{tab:steps,tab:chain}).
A second training run repeats the gain in the new room (\cref{tab:prospective-seed}).

\begin{table}[t]
\centering
\footnotesize
\setlength{\tabcolsep}{0pt}
\begin{tabular*}{\columnwidth}{@{\extracolsep{\fill}}lccccc@{}}
\toprule
New videos & none & unseen & new & both, & both, \\[-1pt]
show & (control) & objects & room & separately & together \\
\midrule
Success (\%) & \oscComposeMain \\
\bottomrule
\end{tabular*}
\caption{\textbf{Videos of separate changes compose.}
Success rate in the new room with the unseen objects (\cref{sec:supp-compose}).}
\label{tab:compose-main}
\end{table}

\noindent\textbf{Videos of separate changes compose.}
Must the videos show two changes together when a new condition combines them?
\Cref{tab:compose-main} tests this in the new room with the unseen objects.
The model with separate videos never sees this combination: it sees the unseen objects in the original room and the new room with the original objects.
Videos of each change, recorded separately, raise success there, and both sets together help as much as videos of the combination, so each change can be recorded alone.

\subsection{Step 2: actions where the readout does not transfer}
\label{sec:collect-regions}\label{sec:design-regions}\label{sec:design-plan}

Step~1 added only videos.
Whether they are enough depends on the readout error of the deployed model in the new condition, before it trains on it (\cref{tab:predict}).

\noindent\textbf{Low readout error: videos suffice.}
The new layouts of step~1 move the objects but keep their categories and the appearance of the scene.
Before the model trains on them, its readout error on a few video-action demonstrations is only slightly above that on known demonstrations (\cref{tab:predict}, first row): the action expert already reads actions there almost as accurately as in known scenes.
Adding 10 video-action demonstrations per task to the videos lowers this error further but brings no gain in success.

\noindent\textbf{High readout error: actions are needed.}
The randomized scenes of RoboTwin~2.0 add clutter and random textures, lighting and table heights to the clean ones~\cite{chen2026robotwin2}.
For a model with actions for clean scenes only, the readout error in randomized scenes is four times as high (last row).
Videos of the randomized scenes help this model, but its success stays at half the all-action level (\cref{tab:regions}): the videos repair future prediction and not the readout (\cref{sec:supp-regions}).
About as many video-action demonstrations, spread over both scene types, bring success to that level.

\noindent\textbf{The higher the readout error, the more actions help.}
The other conditions of \cref{tab:predict} lie between these two.
With unseen objects or in a new room, the readout error rises by half or more, and video-action demonstrations add several points on the tasks that receive them (\cref{sec:supp-prospective}).
In randomized scenes, where it is four times higher, they double the success.
Four conditions give a range, not a threshold.
The check itself is cheap: it needs five video-action demonstrations per task of the new condition and no training.

\begin{table}[t]
\centering
\footnotesize
\setlength{\tabcolsep}{3.4pt}
\resizebox{\columnwidth}{!}{%
\begin{tabular}{@{}lccccc@{}}
\toprule
& \multicolumn{3}{c}{Readout error (mm)} & \multicolumn{2}{c}{Success (\%)} \\
\cmidrule(lr){2-4}\cmidrule(l){5-6}
New condition & known & new & ratio & videos & + actions \\
\midrule
\oscPredictRows
RoboTwin~2.0: randomized & 3.0 & 12.7 & 4.2 & 45.2 & 88.9 \\
\bottomrule
\end{tabular}}
\caption{\textbf{The higher the readout error in a new condition, the more its video-action demonstrations help.}
Readout error of the model before it trains on the new condition, on demonstrations of known conditions and of the new one (VLABench: six tasks; \cref{sec:supp-regions}).
Success with the videos of the new condition, and with 10 video-action demonstrations per task in addition (RoboTwin~2.0: 50; \cref{tab:rt-share,tab:prospective}); the row with unseen objects also has the actions of the earlier step (\cref{tab:chain}).}
\label{tab:predict}
\end{table}

\begin{table}[t]
\centering
\footnotesize
\setlength{\tabcolsep}{3.2pt}
\begin{tabularx}{\columnwidth}{@{}l*{6}{>{\centering\arraybackslash}X}@{}}
\toprule
& \multicolumn{2}{c}{Video-action} & \multicolumn{2}{c}{Video-only} & \multicolumn{2}{c}{Success (\%)} \\
\cmidrule(lr){2-3}\cmidrule(lr){4-5}\cmidrule(l){6-7}
Placement & clean & random. & clean & random. & clean & random. \\
\midrule
Clean only & 50 & 0 & 0 & 0 & 86.4 & 33.1 \\
Clean only & 50 & 0 & 0 & 500 & 88.1 & 45.2 \\
\hlrow Both types & 5 & 50 & 45 & 450 & 88.2 & 89.0 \\
\midrule
All-action & 50 & 500 & 0 & 0 & 90.1 & 89.1 \\
\bottomrule
\end{tabularx}
\caption{\textbf{High readout error: videos do not replace actions.}
Success rate on RoboTwin~2.0, with 1,000 test episodes per scene type; counts are demonstrations per task; the shaded row follows the collection rule.
\emph{Clean only}: actions for clean scenes alone; \emph{both types}: for 10\% of each scene type.}
\label{tab:regions}
\end{table}

\vspace{9pt}
\section{Conclusion}
\label{sec:conclusion}

A WAM can post-train on video-only demonstrations of its target tasks: with actions for only a small share of the demonstrations, it matches training with all actions on two benchmarks.
On our WAM, this needs action tokens that attend to the imagined future, and on a second WAM with such tokens the videos again raise success well above the few-action model.
Future prediction needs many videos and sets the ceiling, and the readout needs few actions, so for a new condition one should record video-only demonstrations first and add a few video-action demonstrations only where the readout does not transfer.

\noindent\textbf{Limitations and future work.}
All results come from simulated benchmarks with scripted experts, and the video-only demonstrations come from the same robot and expert as the video-action ones; we test no real robot and no human video.
Future work will test the rule on a real robot and study how a diffusion model can turn videos of another appearance, such as videos of other robots or of humans, into video-only demonstrations of the robot.

\ifdefined\arxivversion\else
\newpage
\section*{LLM Usage Statement}
We acknowledge the use of large language models (ChatGPT and Claude) as supporting tools throughout the development of this work.
Their use included improving the clarity and readability of the manuscript, searching for relevant literature and assisting with certain coding and visualization tasks.
All LLM-assisted materials, including text, code, references, and mathematical arguments, were carefully examined, validated, and revised by the authors before being incorporated into the final manuscript.

The research questions, methodological choices, experimental procedures, analysis of results, and scientific conclusions were independently developed and established by the authors.
All AI-generated or AI-refined content was reviewed and edited to ensure its correctness and consistency with the authors' original ideas and research findings.
\fi
\iftoggle{cvprfinal}{%
\section*{Acknowledgments}
We acknowledge support from NSF grants IIS-2312840 and IIS-2402952.
We thank the Ohio Supercomputer Center and the National Artificial Intelligence Research Resource (NAIRR) Pilot for providing the computational resources.%
}{}%
{
    \small
    \bibliographystyle{ieeenat_fullname}
    \bibliography{main}
}

\clearpage
\maketitlesupplementary
\appendix

\noindent The appendix gives the evidence behind the main text, in its order.
\Cref{sec:supp-wam} completes the setup of \cref{sec:setup}.
\Cref{sec:supp-main} supports the main result of \cref{sec:result}, \cref{sec:supp-factors} the mechanism and \cref{sec:supp-idm} the causal tests of \cref{sec:factors}, and \cref{sec:supp-collect} the collection rule of \cref{sec:collect}.

\FloatBarrier
\ifdefined\oscChainRows\else\newcommand{\oscCosmosTrackRows}{%
Few-action & 45.0 & 24.7 & 39.4 & 43.5 & 22.8 & 35.1 \\
\hlrow Mixed & 66.0 & 33.3 & 51.2 & 62.4 & 28.5 & 48.3 \\
All-action & 69.5 & 34.4 & 52.8 & 68.2 & 30.4 & 51.1 \\
}
\newcommand{\oscSeedRows}{%
Control (old data only) & 42.9 & 48.2 & 44.3 & 50.2 \\
+ videos & 63.7 & 68.9 & 64.7 & 65.2 \\
+ videos + 10 actions per task & 66.6 & 76.7 & 62.8 & 76.0 \\
}
\newcommand{\oscProspectiveRows}{%
\multicolumn{4}{@{}l}{\textit{New layouts}} \\
\;Control (old data only) & 61.8 & 77.7 & 13.5 \\
\;+ videos & 67.2 & 78.4 & 14.1 \\
\;+ videos + 10 actions per task & 65.3 & 78.9 & 12.1 \\
\midrule
\multicolumn{4}{@{}l}{\textit{New appearance}} \\
\;Control (old data only) & 42.9 & 48.2 & 25.8 \\
\;+ videos & 63.7 & 68.9 & 17.5 \\
\;+ videos + 10 actions per task & 66.6 & 76.7 & 12.7 \\
}
\newcommand{\oscChainRows}{%
Control (old data only) & 61.8 & 77.7 & 41.6 & 52.1 & 16.6 & 20.0 & 81.4 & 63.6 & 40.8 \\
Videos & 67.2 & 78.4 & 55.2 & 68.7 & 46.2 & 51.3 & 82.4 & 67.4 & 60.4 \\
Videos + 10 actions per task & 65.3 & 78.9 & 52.9 & 75.2 & 52.5 & 63.4 & 81.8 & 69.0 & 55.2 \\
}
\newcommand{\oscStepsRows}{%
None (control) & 61.8 & 41.6 & 16.6 & 81.4 \\
\hlrow 100 per task and step & 67.2 & 55.2 & 46.2 & 82.4 \\
}
\newcommand{\oscPredictRows}{%
VLABench: new layouts & 10.5 & 13.0 & 1.2 & 78.4 & 78.9 \\
VLABench: unseen objects & 12.1 & 17.8 & 1.5 & 68.7 & 75.2 \\
VLABench: new room & 10.5 & 22.7 & 2.2 & 68.9 & 76.7 \\
}
\newcommand{\oscLORKnown}{11.4}
\newcommand{\oscLORNew}{20.7}
\newcommand{\oscLORRatio}{1.8}
\newcommand{\oscLORVid}{51.3}
\newcommand{\oscLORAct}{63.4}
\newcommand{\oscMainSeedRows}{%
\hlrow Mixed, second run & 84.2 & 42.6 & 62.7 & 74.4 & 44.9 & 61.8 \\
All-action, second run & 83.4 & 42.6 & 57.7 & 73.0 & 50.3 & 61.4 \\
}
\newcommand{\oscComposeMain}{16.1 & 33.2 & 28.8 & 43.1 & 43.1}
\fi %
\section{Setup}
\label{sec:supp-wam}

This section completes \cref{sec:setup}: the model and its objectives, the training recipe, the benchmarks and the training protocols.

\subsection{Model and objectives}
\label{sec:supp-model}

\noindent\textbf{Two experts.}
The WAM consists of two transformer experts with separate weights that attend jointly in every layer, following OpenWAM~\cite{wang2026openwam}.
The video expert starts from the video diffusion model Wan2.2-TI2V-5B~\cite{wan2025wan} and processes the tokens of the current and future frames; the action expert processes the tokens of the action chunk.
A frozen video autoencoder encodes the frames into latents, for which the main text keeps the symbols $f_0$ and $F$.
Both experts attend through cross-attention to the state $s_0$ and to the instruction $L$.
In all our runs, both experts start from the pretrained OpenWAM-$\alpha$ checkpoint~\cite{wang2026openwam}.
Its model card states that it was pretrained on about 6,400 hours of video, 70\% from robots (real and simulated) and 30\% egocentric human video.
The pretraining data contain neither VLABench nor RoboTwin~2.0.
A training window covers 3.3\,s at 10\,Hz: one latent of the current frame, two latents of the future frames and a chunk of 32 actions.

\noindent\textbf{Attention mask.}
The current-frame tokens attend only to themselves, the future-frame tokens attend to the current frame and to each other, and the action tokens attend to all video tokens and to each other (\cref{fig:designs}b).
No video token attends to the actions, so the video expert predicts the future without them: it models $p(F\mid f_0,L)$ alone.
With the recorded future of a demonstration as input, the action expert acts as an IDM; with a future predicted from noise, it acts as a policy.
\Cref{sec:tests-future} compares this imagined-future policy with the current-frame policy.

\noindent\textbf{Objectives.}
With the notation of \cref{sec:setup}, the two flow-matching losses are
\begin{align}
\Lvid(\theta;w)&=\mathbb{E}\,\big\|u_\theta(f_0,F^\tau,\tau;c)-(\varepsilon_F-F)\big\|^2, \label{eq:lvid}\\
\Lact(\theta,\psi;w)&=\mathbb{E}\,\big\|v_\psi\big(A^\sigma,\Phi_\theta(f_0,F^\tau,\tau;c),\sigma;c\big)\nonumber\\
&\qquad\qquad-(\varepsilon_A-A)\big\|^2, \label{eq:lact}
\end{align}
where the action tokens attend to the video features $\Phi_\theta$ and $f_0$ stays clean.
$\Lvid$ depends on neither $A$ nor $\psi$, because no video token attends to the actions.
$\Lvid$ is therefore defined on every demonstration, whereas $\Lact$ needs actions and also trains the video expert through $\Phi_\theta$.

\subsection{Training and inference}
\label{sec:supp-impl}\label{sec:supp-inference}

\noindent\textbf{One stage.}
We train on $\dlab\cup\dunl$ in one stage, starting from the pretrained WAM.
Each micro-batch of the mixed model holds four video-action and four video-only samples; the few-action and all-action models use eight video-action samples.
Video-action samples contribute both losses.
Video-only samples contribute only $\Lvid$, with an empty state token and unscored noise in place of the actions.
We average both losses over all eight samples, so a sample without a term contributes zero.
We infer no actions and train no auxiliary model.

\noindent\textbf{Noise levels.}
At $\tau{=}1$, the future is pure noise, so the video expert predicts the future from the current frame alone.
We call this one-pass prediction the imagined future, and the action expert then acts as the policy.
At $\tau{=}0$, the future is the recorded future, and the action expert acts as an IDM.
Timestep schedules for video generation rarely sample these two levels, so we sample both explicitly, together with intermediate levels.
Each video-action sample first draws one of three types: policy ($\tau{=}1$, with probability 0.45), IDM ($\tau{=}0$, with probability 0.15) or interior (with probability 0.40).
At $\tau{=}1$, $\Lvid$ has weight 1, because the default weighting of OpenWAM is zero at this level.
At $\tau{=}0$, the recorded future is an input, so we drop $\Lvid$ and remove the instruction and the state.
Video-only samples use $\tau{=}1$ with probability 0.75 and the interior with probability 0.25.

\noindent\textbf{Inference.}
At test time, the future latents start from noise ($\tau{=}1$).
The video expert runs once, and the action expert denoises the chunk in $K{=}10$ flow-matching steps.
The video features stay fixed across these steps, because no video token attends to the actions.
The robot executes the whole 32-step chunk before the model predicts the next chunk.

\noindent\textbf{Optimization.}
We use AdamW with a learning rate of $10^{-4}$ and a global batch of 192 samples; a 6,000-step run takes about 11\,h on four H100 GPUs.

\subsection{Benchmarks and evaluation}
\label{sec:supp-bench}

\noindent\textbf{VLABench.}
From VLABench~\cite{zhang2024vlabench}, we use the released fine-tuning set: ten of its 100 language-conditioned tabletop task categories, for a Franka arm with three cameras, with 500 expert demonstrations per task.
Most tasks require selecting the right object among similar ones, such as a mahjong tile, a playing card or a chemistry tube.
Each action is the end-effector pose for the next step and a binary gripper command, at 10\,Hz.
We hold out 200 demonstrations (20 per task) for analysis and train on the other 4,800.
At 20\%, $\dlab$ has 1,000 demonstrations (100 per task) and $\dunl$ the other 3,800; the shares of 10, 5 and 2\% keep the actions of 50, 25 and 10 demonstrations per task.

\noindent\textbf{RoboTwin~2.0.}
RoboTwin~2.0~\cite{chen2026robotwin2} contains 50 bimanual tasks for an AgileX robot with a head camera and two wrist cameras.
Each task has 50 demonstrations in clean scenes and 500 in randomized scenes, with clutter, random backgrounds, random lighting and random table heights.
Each action holds the end-effector poses and gripper commands of both arms.
$\dlab$ holds the first 2 clean and the first 20 randomized demonstrations of each task, 4\% of each kind, and $\dunl$ holds the other 26,400.
Three other splits give actions to 10\% of each kind, to all clean and 50 randomized demonstrations per task (18\%; \cref{tab:rt-share}), or to the clean demonstrations only (\cref{sec:design}).
All RoboTwin~2.0 models train for 12,000 steps, with equal numbers of clean and randomized demonstrations in each batch.

\noindent\textbf{Evaluation.}
We use five of VLABench's six test tracks, with 50 fixed scenes per task each (10 for insert\_flower on Track~2); Track~5, cross-task transfer, has no fixed split in the benchmark.
Track~1 is the in-distribution track: its test scenes are new episodes drawn from the same distribution as the training demonstrations.
The test scenes of all tracks are the benchmark's fixed evaluation episodes, which are separate from the training demonstrations.
Of the four generalization tracks, Track~2 uses new object categories in new layouts; Track~4 keeps the test scenes and targets of Track~1 and rephrases the instruction; Track~3 keeps most of them and gives a common-sense instruction (it replaces two tasks by variants); Track~6 keeps them and changes the room and the textures.
RoboTwin~2.0 models run on the first 20 of the 100 evaluation seeds of each task, in clean and in randomized scenes.
We compare two models by the paired difference of their outcomes on the same scenes and its 95\% confidence interval, and we call them different only when this interval excludes zero.
With about 500 episodes per track, the interval has a half-width of 3.5 to 5 points on one track and of about 2 points on the five-track mean.
Rates are over the episodes that a model completes, and paired differences over the episodes that both models complete.
We train the models of the main comparisons a second time with another seed: the 20\% mixed and all-action models (\cref{tab:main-seed}) and the new-appearance configurations (\cref{tab:prospective-seed}).

\noindent\textbf{Reference results.}
Both all-action models are strong references.
On VLABench, the benchmark's released $\pi_0$ checkpoint~\cite{black2024pi0}, fine-tuned on 5,000 demonstrations of the ten tasks, reports 47.0\% on Track~1 and 29.4\% on average over the five tracks that we use.\footnote{\url{https://huggingface.co/VLABench/pi0-primitive-10task}}
Our all-action model and even our few-action model at 20\% exceed both numbers (\cref{tab:main}).
On RoboTwin~2.0, the benchmark trains one policy per task on the 50 clean demonstrations and reports 46.4\% in clean and 16.3\% in randomized scenes for $\pi_0$, and 28.0\% and 0.6\% for Diffusion Policy~\cite{chen2026robotwin2,chi2023diffusionpolicy}.
Our model with actions for the same 50 clean demonstrations per task, trained on all tasks at once, exceeds these numbers in both scene types (the clean-only placement of \cref{tab:regions}).
These numbers come from other training protocols, so they give context and are not matched baselines.

\subsection{Training protocols}
\label{sec:supp-baselines}\label{sec:supp-protocols}

\noindent\textbf{Overview.}
The main results (\cref{sec:result-main}) use \emph{one-stage} training, for 9,000 steps on VLABench and 12,000 on RoboTwin~2.0; only the 20\% few-action model is a continuation run.
The ablations use a \emph{continuation} protocol, which trains the few-action model (6,000 steps; 9,000 at 5\% and 2\%) for 3,000 more on the data under test; LAPA and the comparison of attention masks (\cref{sec:tests-future}) use one-stage runs of 6,000 steps.
We treat differences of up to 2 points between two models as ties, which is about the half-width of the confidence interval on the five-track mean.
We run about 500 episodes per VLABench track and 1,000 per RoboTwin~2.0 scene type.
Error bars give 95\% binomial intervals over episodes.

\noindent\textbf{Continuation protocol.}
For the imagined-future policy, the runs with inferred actions (\cref{tab:labels-share}) continue the 6,000-step few-action model for 3,000 steps.
The 5\% and 2\% columns of \cref{tab:labels-share} continue the 9,000-step few-action model of their share.
Each micro-batch holds four video-action and four video-only samples, and the few-action row uses eight video-action samples.

\noindent\textbf{Early stopping of the few-action model.}
The few-action model succeeds most often at its last checkpoint, so it is not overtrained: no paired interval of the difference between an earlier checkpoint and the last one lies above zero (\cref{tab:earlystop}).

\begin{table}[h]
\centering
\small
\setlength{\tabcolsep}{4pt}
\resizebox{\columnwidth}{!}{%
\begin{tabular}{@{}llc@{}}
\toprule
Few-action run & Earlier checkpoints (steps) & Last checkpoint \\
\midrule
20\%, 6,000 steps & 52.1 (3,000), 58.9 (4,500) & \textbf{60.0} \\
20\%, 9,000 steps & 60.1 (6,000) & \textbf{61.9} \\
5\%, 9,000 steps & 29.2 (6,000) & \textbf{30.5} \\
\bottomrule
\end{tabular}}
\caption{\textbf{The last checkpoint of the few-action model is its best.}
Track~1 success rate (\%) of intermediate and last checkpoints.
Only the checkpoint after 3,000 steps lies significantly below the last one of its run (paired 95\% interval).}
\label{tab:earlystop}
\end{table}

\section{Evidence for the main result}
\label{sec:supp-main}

This section supports \cref{sec:result}: the results by track and scene type, the second WAM, the baselines with inferred and with latent actions, and the two policy designs.

\subsection{Results by track and scene type}

\Cref{tab:main} gives the results of \cref{fig:main} by test track and scene type.
At 20\%, on every VLABench track, the confidence interval of the difference between the mixed model and the all-action model includes zero.
At every share, the mixed model exceeds the few-action model on every track.
\Cref{tab:rt-share} gives the RoboTwin~2.0 results at every share.

\begin{table*}[t]
\centering
\small
\setlength{\tabcolsep}{4pt}
\begin{tabular}{@{}lccccccccc@{}}
\toprule
& \multicolumn{6}{c}{VLABench} & \multicolumn{3}{c}{RoboTwin~2.0} \\
\cmidrule(lr){2-7}\cmidrule(l){8-10}
Training data & In-dist. & Category & Common. & Instr. & Texture & Avg. & Clean & Random. & Avg. \\
\midrule
Few-action ($r$ video-action) & 60.4 & 27.4 & 46.2 & 50.6 & 35.4 & 44.0 & 74.3 & 76.2 & 75.3 \\
\hlrow Mixed ($r$ video-action + $(1{-}r)$ video-only) & 82.2 & \textbf{40.2} & \textbf{59.8} & \textbf{73.2} & 47.0 & \textbf{60.5} & 87.3 & 88.0 & 87.7 \\
All-action (100\% video-action) & \textbf{83.8} & 40.0 & 58.8 & 69.9 & \textbf{48.3} & 60.2 & \textbf{90.1} & \textbf{89.1} & \textbf{89.6} \\
\midrule
\multicolumn{10}{@{}l}{\textit{Other shares on VLABench}} \\
Few-action, 10\% & 47.0 & 25.2 & 34.6 & 36.9 & 29.6 & 34.7 & & & \\
\hlrow Mixed, 10\% & 79.0 & 39.2 & 59.4 & 69.2 & 44.7 & 58.3 & & & \\
Few-action, 5\% & 30.5 & 18.7 & 22.5 & 26.4 & 17.3 & 23.1 & & & \\
\hlrow Mixed, 5\% & 74.6 & 38.9 & 53.9 & 68.0 & 42.9 & 55.7 & & & \\
Few-action, 2\% & 19.2 & 13.9 & 9.9 & 12.9 & 9.5 & 13.1 & & & \\
\hlrow Mixed, 2\% & 57.6 & 33.7 & 38.1 & 52.0 & 25.7 & 41.4 & & & \\
\bottomrule
\end{tabular}
\caption{\textbf{Video-only demonstrations raise success on every track and scene type, at every share.}
Success rate (\%) with a share $r$ of video-action demonstrations alone, with the other $1{-}r$ added as video-only demonstrations, and with 100\% video-action demonstrations.
In the top rows, the share $r$ is 20\% on VLABench and 4\% on RoboTwin~2.0.
The bottom rows give the other VLABench shares, and \cref{tab:rt-share} the other RoboTwin~2.0 shares.
The averages are the points of \cref{fig:main}.
The VLABench columns give Tracks 1 (in-distribution), 2, 3, 4 and 6.
The 20\% few-action row is the continuation run without video-only demonstrations, which also trains for 9,000 steps.}
\label{tab:main}
\end{table*}

\begin{table}[t]
\centering
\small
\setlength{\tabcolsep}{4pt}
\begin{tabular}{@{}lcccccc@{}}
\toprule
& \multicolumn{2}{c}{Few-action} & \multicolumn{2}{c}{Mixed} & \multicolumn{2}{c}{All-action} \\
\cmidrule(lr){2-3}\cmidrule(lr){4-5}\cmidrule(l){6-7}
$r$ & clean & random. & clean & random. & clean & random. \\
\midrule
4\% & 74.3 & 76.2 & 87.3 & 88.0 & 90.1 & 89.1 \\
10\% & 83.2 & 85.9 & 88.2 & 89.0 & 90.1 & 89.1 \\
18\% & 88.6 & 87.2 & 89.8 & 88.9 & 90.1 & 89.1 \\
\bottomrule
\end{tabular}
\caption{\textbf{On RoboTwin~2.0, video-only demonstrations close the gap at 4\% and 10\%; at 18\%, the few-action model no longer needs them.}
Success rate (\%) in clean and randomized scenes after 12,000 steps.
At 4\% and 10\%, the video-action demonstrations are a share $r$ of each scene type.
At 18\%, they are all 50 clean and 50 of the 500 randomized demonstrations per task.}
\label{tab:rt-share}
\end{table}

\noindent\textbf{A second training run.}
We train the 20\% mixed model and the all-action model a second time with another seed (\cref{tab:main-seed}).
On the five-track mean, each model changes by about 1 point between its two runs, and the two models stay within 1 point of each other in both.

\begin{table}[h]
\centering
\small
\setlength{\tabcolsep}{4pt}
\resizebox{\columnwidth}{!}{%
\begin{tabular}{@{}lcccccc@{}}
\toprule
Model at 20\% & In-dist. & Category & Common. & Instr. & Texture & Avg. \\
\midrule
\hlrow Mixed, first run & 82.2 & 40.2 & 59.8 & 73.2 & 47.0 & 60.5 \\
All-action, first run & 83.8 & 40.0 & 58.8 & 69.9 & 48.3 & 60.2 \\
\midrule
\oscMainSeedRows
\bottomrule
\end{tabular}}
\caption{\textbf{A second training run repeats the main result on the five-track mean.}
Success rate (\%) on the five VLABench tracks of two runs with different seeds (one stage, 9,000 steps); the first runs are those of \cref{tab:main}.}
\label{tab:main-seed}
\end{table}

\ifsecondwam
\subsection{A second WAM}
\label{sec:supp-cosmos}

\noindent\textbf{Setup.}
To test whether the finding depends on OpenWAM, we repeat the three models at 20\% on a WAM built on the Edge model of Cosmos~3~\cite{nvidia2026cosmos3}, with the same data, split and evaluation on the five tracks.
Unlike OpenWAM, this WAM has no separate action expert: one network denoises the future frames and the action chunk jointly from the current frame, the state and the instruction.
The tokens of the future frames and of the actions form one sequence, in which every token attends to all others, so the action tokens attend to the future.
Every video-action window trains this joint prediction, and every video-only window trains the prediction of the future frames alone; the mixed model draws half of each batch from each set.
We report every model after 24,000 iterations.

\begin{table}[h]
\centering
\small
\setlength{\tabcolsep}{4pt}
\resizebox{\columnwidth}{!}{%
\begin{tabular}{@{}lcccccc@{}}
\toprule
Model & In-dist. & Category & Common. & Instr. & Texture & Avg. \\
\midrule
\oscCosmosTrackRows
\bottomrule
\end{tabular}}
\caption{\textbf{The second WAM on the five VLABench tracks.}
Success rate (\%) of its few-action, mixed and all-action models at 20\% after 24,000 iterations; columns as in \cref{tab:main} (Tracks 1, 2, 3, 4 and 6).}
\label{tab:cosmos}
\end{table}

\noindent\textbf{Results.}
Video-only demonstrations raise success over the few-action model on every track, and the mixed model stays below the all-action model (\cref{tab:cosmos}).
\fi

\subsection{Inferred actions}
\label{sec:supp-labels}

This subsection details the first family of baselines of \cref{sec:result-idm}: action targets for the video-only demonstrations.

\noindent\textbf{Action targets for $\dunl$.}
Inferred actions, and ground truth used as inferred actions, supervise the video-only demonstrations only at $\tau{=}1$.
The IDM therefore never trains on its own inferred actions.
Ground-truth actions used as video-action data supervise all sample types, as for $\dlab$.
As an IDM, the WAM infers actions from the recorded future, without instruction or state, with 4 denoising steps averaged over 8 noise seeds.
The separate IDM continues the few-action model of its share for 2,000 steps on the video-action demonstrations alone, without the state.

\noindent\textbf{Inferred actions do not help a WAM.}
We give the WAM inferred actions for the 3,800 video-only demonstrations and continue it for 3,000 steps (\cref{tab:breadth}; 20\% column of \cref{tab:labels-share}).
On $\dunl$, the actions inferred by the WAM itself have a mean position error of 9.9\,mm and those of the separate IDM 15.1\,mm.
Neither the WAM itself nor a separately trained IDM, as in VPT and DreamGen, raises success over the video loss alone, and neither do ground-truth actions, used as inferred actions or as video-action data; with the WAM's own inferred actions, success is slightly lower.
At this share, action targets for the video-only demonstrations are therefore not what limits the WAM.
Wrong targets can still hurt: actions inferred by CLAM, the least accurate targets, lower success (\cref{sec:supp-ssil}).

\noindent\textbf{Fewer video-action demonstrations.}
With 5\% or 2\% video-action demonstrations, ground-truth actions for $\dunl$ raise success over the video loss alone, so action targets can help there, but inferred actions still do not (\cref{tab:labels-share}).
At 5\%, actions inferred by the WAM itself (target error 16.9\,mm, success 63.6\%) or by a separate IDM do not change success (both paired intervals include zero), and at 2\%, actions inferred by a separate IDM lower it.
The WAM and the separate IDM infer actions less accurately at lower shares, because they train on the same few video-action demonstrations.

\begin{table}[h]
\centering
\small
\setlength{\tabcolsep}{4pt}
\resizebox{\columnwidth}{!}{%
\begin{tabular}{@{}lccc@{}}
\toprule
\textit{(a) Success rate (\%)} & 20\% & 5\% & 2\% \\
\midrule
No $\dunl$ & 60.4 & 30.0 & 16.9 \\
\hlrow None (video loss only) & \textbf{81.8} & 67.1 & 52.8 \\
Actions inferred by a separate IDM & 80.4 & 64.3 & 42.3 \\
Ground-truth actions, used as inferred actions & 80.6 & \textbf{73.4} & \textbf{62.4} \\
\midrule
\textit{(b) Error of the inferred targets (mm)} & 20\% & 5\% & 2\% \\
\midrule
Actions inferred by a separate IDM & 15.1 & 18.2 & 32.0 \\
\bottomrule
\end{tabular}}
\caption{\textbf{With fewer video-action demonstrations, ground-truth actions for $\dunl$ help, but inferred actions do not.}
Track~1 success rate (\%) of continuation runs at three shares of video-action demonstrations; the 20\% column gives the runs of \cref{tab:breadth}.
The 5\% and 2\% runs continue the few-action model of their share, which succeeds in 30.5\% and 19.2\% of the episodes.
(b) Mean end-effector position error of the targets on $\dunl$; ground-truth targets have none.}
\label{tab:labels-share}
\end{table}

\subsection{Latent-action baselines}
\label{sec:supp-ssil}

The second family of baselines of \cref{sec:result-idm} replaces the missing actions with latent actions.
We reproduce LAPA~\cite{ye2025lapa} and CLAM~\cite{liang2025clam} on our WAM.
The baselines and the mixed model then share the model, the pretrained checkpoint, the data ($\dlab$ and $\dunl$ at 20\%), the noise schedule, the batch composition and the evaluation.
For LAPA, the video-only demonstrations train the policy through their latent actions, as in the original method.
For CLAM, the video-only demonstrations keep the video loss and add CLAM's decoded actions as targets.

\noindent\textbf{LAPA.}
LAPA has three stages: a latent action model with a discrete code, pretraining of the policy on the latent actions of all demonstrations, and fine-tuning on the video-action demonstrations with their ground-truth actions.
Our latent action model keeps LAPA's code of four tokens with eight values each, encodes pairs of frames 0.4\,s apart (LAPA: about 0.6\,s) and quantizes with finite scalar quantization in place of LAPA's quantizer.
The second stage trains the WAM for 3,000 steps on all 4,800 demonstrations with the latent action as the action target, and the third for 3,000 steps on $\dlab$ with the ground-truth actions.

\noindent\textbf{CLAM.}
We reimplement CLAM in our pipeline from the official code, and the outputs match the official implementation to within $2\times10^{-6}$.
CLAM trains a continuous latent action model on the frames of all demonstrations and, jointly, an action decoder on action-labeled data, for which we use $\dlab$.
Its inverse dynamics model and its decoder then infer actions for $\dunl$, with a position error of 43.5\,mm, and the WAM trains on these actions as absolute targets for $\dunl$ under the continuation protocol (\cref{tab:breadth}).
\noindent\textbf{Both baselines end about 10 points below the mixed model.}
LAPA exceeds the few-action model, so its latent actions carry information about the ground-truth actions, but it stays below the mixed model (\cref{tab:breadth}).
CLAM's decoded actions, added to the video loss, lower success relative to the video loss alone, and this model stays above the few-action model.
The two baselines do not differ from each other.
The video loss alone adds about twice as much to the few-action model as either baseline does, without a latent action model.

\subsection{Current-frame and imagined-future policies}
\label{sec:supp-design}

This subsection details the comparison of \cref{sec:tests-future}.

\noindent\textbf{Matched recipe.}
Both policies of \cref{fig:designs} use our recipe (\cref{sec:supp-impl}) and differ only in the attention mask.
The current-frame policy uses the mask of Fast-WAM: the action tokens attend only to the clean current frame, and no video token attends to the actions.
It is our implementation of this design, not the released Fast-WAM model.
The few-action model of each policy and its all-action version train in one stage.
The first three rows of \cref{fig:designs} continue this few-action model for 3,000 steps under the continuation protocol (\cref{sec:supp-protocols}): on $\dlab$ alone, with the video-only demonstrations, and with inferred actions for them.
The inferred actions of the current-frame policy are those of the separate IDM of \cref{tab:labels-share}, with a position error of 15.1\,mm.

\noindent\textbf{Without video-only demonstrations.}
Without video-only demonstrations, the imagined-future policy already exceeds the current-frame policy at 20\%, by less than half of their difference with these demonstrations, and the two do not differ at 100\% with equal training length; the two policies thus separate mainly when video-only demonstrations enter.

\subsection{Attention of the action tokens}
\label{sec:supp-attention}

The imagined-future policy can use the future only if its action tokens attend to it, so we measure where they attend.

\begin{figure*}[t]
\centering
\input{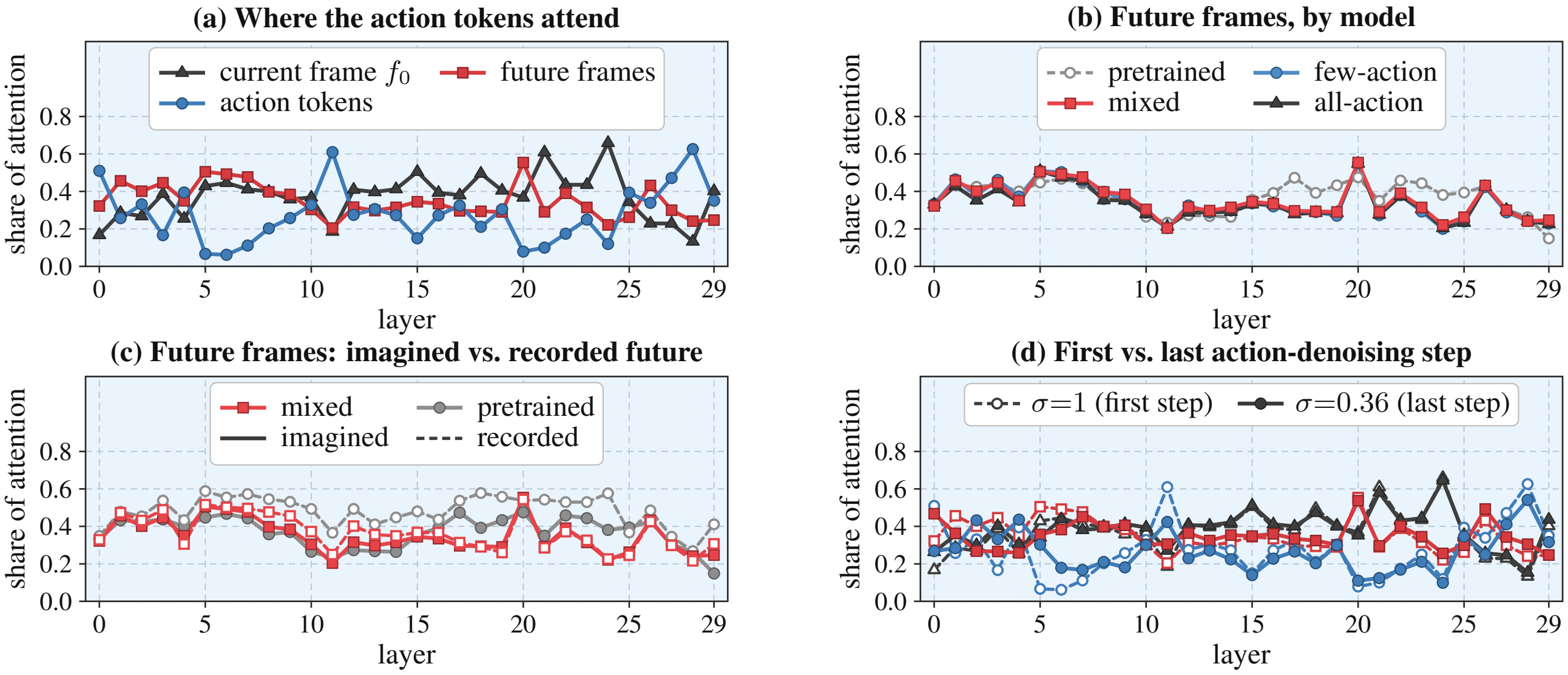}
\caption{\textbf{Video-only demonstrations do not change where the action tokens attend.}
Each curve gives the share of the action tokens' attention per layer, on 256 held-out windows, for models after 6,000 steps.
(a) The mixed model with the imagined future, at the first action-denoising step.
(b) Share on the imagined future frames in each model.
(c) Share on the future frames with the imagined and with the recorded future.
(d) The same model at the first ($\sigma{=}1$) and the last ($\sigma{=}0.36$) of the ten action-denoising steps, with colors as in (a).}
\label{fig:attention}
\end{figure*}

\noindent\textbf{The action tokens attend to the imagined future in every layer.}
We record the attention weights of the action tokens in every layer on 256 held-out windows and sum them over the current-frame tokens, the future-frame tokens and the action tokens.
In the mixed model, the future frames receive 35\% of the attention on average over the layers, the current frame 37\% and the action tokens 28\% (\cref{fig:attention}a).
With the recorded future, the future frames receive only slightly more of the attention than with the imagined future (37\% against 35\%; \cref{fig:attention}c).
The three post-trained models attend in the same way: per layer, the three shares differ by at most 6 points between any two of them (\cref{fig:attention}b), and they change by at most 1.4 points across the denoising steps (\cref{fig:attention}d).

\section{Evidence for the mechanism}
\label{sec:supp-factors}

This section supports \cref{sec:factors-probes,sec:factors-amount}: how the probes are computed, why the readout probe uses $\tau{=}0.25$, the values behind \cref{fig:factorshare}, and where the few-action model fails.

\subsection{Probe protocol}
\label{sec:supp-probe}

We first give the windows and the predictions that the two probes use.

\noindent\textbf{Windows.}
The held-out probes use the 200 held-out demonstrations, 20 per task.
One set takes 128 windows at a fixed stride over all their windows.
The probes on $\dunl$ and on $\dlab$ take 128 windows each at a fixed stride.
Every model and checkpoint receives the same windows and the same noise, so we pair the differences over windows and judge each by its standard error.

\noindent\textbf{Predictions and metrics.}
The IDM prediction denoises the action chunk in 10 steps from the recorded future at $\tau{=}0$, with an empty instruction and no state.
The policy prediction uses the future at $\tau{=}1$, the instruction and the state, from the same action noise.
Each error is the mean Euclidean distance between the predicted and the recorded end-effector positions over the 32-step chunk (\cref{eq:ero}); steps past the end of a demonstration are left out of the mean.
The future-prediction error follows \cref{eq:efp}.
The error of the IDM prediction is the IDM error; it differs from the readout error of \cref{eq:ero} in its clean future and in its missing instruction and state.
To exchange experts, we replace the 1.02B action-expert parameters with those of another checkpoint, because all runs share identical normalization statistics.

\noindent\textbf{Open-loop error.}
The open-loop error $e_{\mathrm{ol}}$ is the readout error of \cref{eq:ero} with noise in place of the future ($\tau{=}1$), the instruction and the state, as at test time.
It measures the whole policy, and $e_{\mathrm{ol}}-e_{\mathrm{ro}}$ is the error that future prediction adds.
\Cref{tab:supp-share} lists it next to the two probes.

\begin{figure*}[t]
\centering
\includegraphics[width=\textwidth]{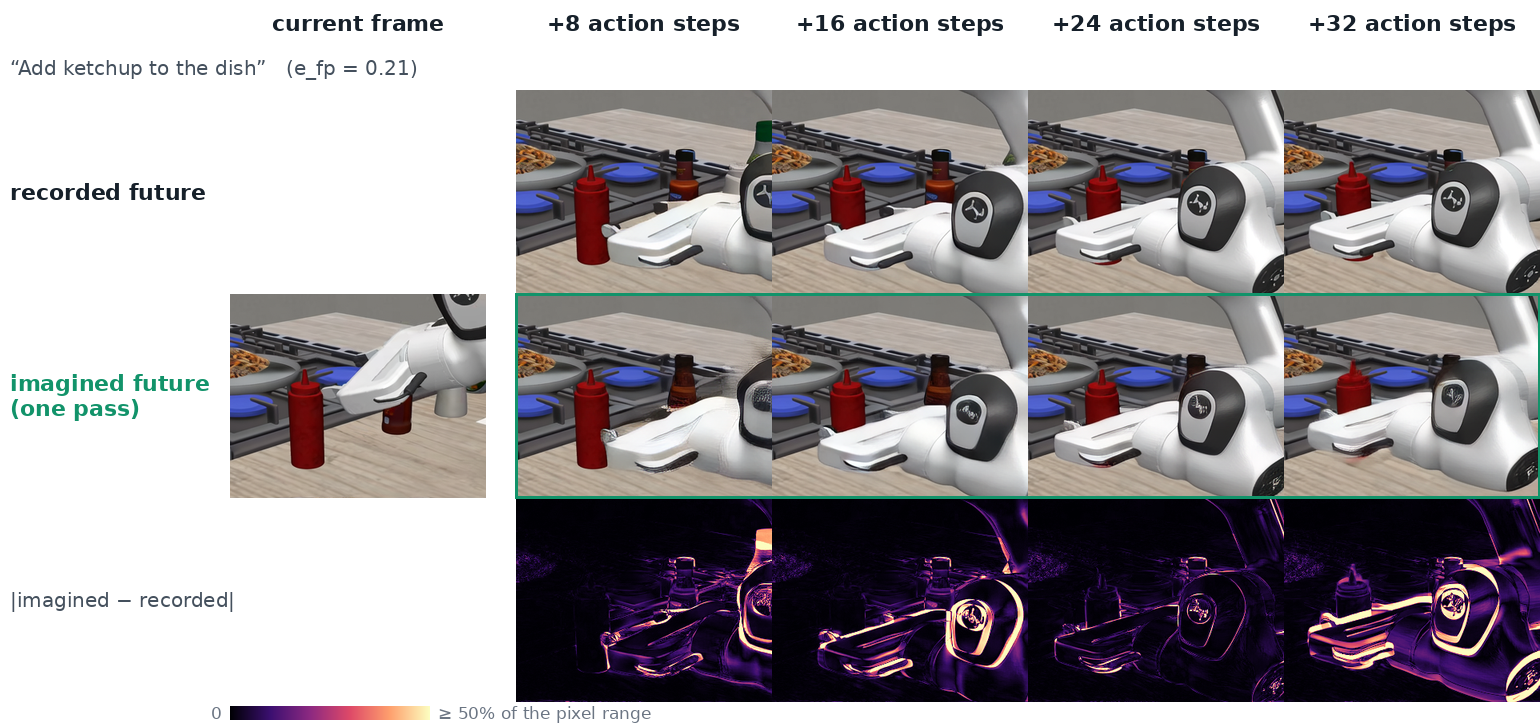}
\caption{\textbf{The one-pass estimate of the future.}
A held-out window of the add-condiment task (``Add ketchup to the dish'', $e_{\mathrm{fp}}=0.21$), front camera.
We decode it from the latents of the mixed model at 20\%.
Rows: the recorded future, the one-pass estimate $\hat F$ of \cref{eq:fhat} and their absolute difference (mean over the color channels, 0 to 50\% of the pixel range).
Columns: 8 to 32 action steps ahead; the current frame is on the left.}
\label{fig:supp-decode}
\end{figure*}

\noindent\textbf{Decoded estimates.}
\Cref{fig:supp-decode} decodes the one-pass estimate of \cref{eq:fhat} for a held-out window of the mixed model at 20\%.
The estimate reproduces the scene, the objects and the direction of the arm's motion, and blurs the arm where the possible futures differ.
The difference to the recorded future concentrates on the arm and on the grasped object.

\subsection{Noise level of the readout probe}
\label{sec:supp-factors-tau}

The readout probe of the main text reads the recorded future at $\tau{=}0.25$, and this subsection explains the choice.

\noindent\textbf{Readout error.}
The readout prediction replaces the pure noise of the policy prediction with the recorded future at noise level $\tau$.
The video expert receives $f_0$ and $F^\tau$ with the instruction and the state.
The action expert denoises the chunk in 10 steps from the same action noise as the policy prediction.
At $\tau{=}1$, this prediction equals the policy prediction on every window.

\noindent\textbf{Choice of $\tau$.}
We use $\tau{=}0.25$ for the readout error, because $\tau{=}0.1$ and $\tau{=}0.05$ change the action errors by less than 1\,mm, and $\tau{=}0$ raises them (\cref{tab:supp-smalltau}).
Training never pairs a clean future with the instruction and the state, because IDM samples drop both and all other samples have $\tau>0$.
With this unseen input at $\tau{=}0$, the action error of every model rises.
The IDM prediction (\cref{sec:supp-idm}) uses the clean future without the instruction and the state, and errs slightly more than the prediction at $\tau{=}0.25$.

\begin{table}[t]
\centering
\footnotesize
\setlength{\tabcolsep}{2.6pt}
\begin{tabular}{@{}lcccccc@{}}
\toprule
& \multicolumn{3}{c}{$\dunl$} & \multicolumn{3}{c}{Held-out} \\
\cmidrule(lr){2-4}\cmidrule(l){5-7}
Input & Few & Mix & All & Few & Mix & All \\
\midrule
$\tau{=}0.25$ & 10.4 & 9.2 & 6.5 & 9.0 & 8.4 & 6.8 \\
$\tau{=}0.1$ & 10.1 & 9.5 & 7.0 & 8.8 & 8.6 & 6.9 \\
$\tau{=}0.05$ & 10.2 & 10.0 & 7.2 & 9.0 & 8.8 & 7.1 \\
$\tau{=}0$ & 15.3 & 16.6 & 13.0 & 13.4 & 15.4 & 12.9 \\
IDM & 12.2 & 10.7 & 7.9 & 11.3 & 10.3 & 7.9 \\
\bottomrule
\end{tabular}
\caption{\textbf{Noise levels below 0.25 change the action errors by less than 1\,mm, and the clean future raises them.}
Action error (mm) of the three 9,000-step models at 20\%, which receive the recorded future at noise level $\tau$ with the instruction and the state.
IDM: the clean future without the instruction and the state.
Few, Mix and All: the few-action, mixed and all-action models.
Each value averages 128 windows.
The readout error uses $\tau{=}0.25$.}
\label{tab:supp-smalltau}
\end{table}

\noindent\textbf{Estimate of the future.}
At level $\tau$, the video expert estimates the future latents as $\hat F_\tau=F^\tau-\tau\,u_\theta(f_0,F^\tau,\tau;c)$.
At $\tau{=}1$, the input is pure noise $\varepsilon_F$ and the training target is $\varepsilon_F-F$, so the trained velocity approximates $\mathbb{E}[\varepsilon_F-F\mid f_0,c]=\varepsilon_F-\mathbb{E}[F\mid f_0,c]$, and the one-pass estimate $\hat F=\hat F_1$ of \cref{eq:fhat} approximates the mean future $\mathbb{E}[F\mid f_0,c]$; the future-prediction error (\cref{eq:efp}) uses this estimate.
We report $\mathrm{MSE}(\hat F_\tau,F)/\mathrm{MSE}(f_0,F)$, which equals the future-prediction error at $\tau{=}1$.
On held-out windows, this error at $\tau{=}0.25$ is about one eighth of its value at $\tau{=}1$ for every model with at least 20\% video-action demonstrations.
The input at $\tau{=}0.25$ thus reveals most of the recorded future.

\subsection{Both parts at 20\% and across shares}
\label{sec:supp-factors-data}\label{sec:supp-factors-share}

\Cref{fig:factorshare} shows the two errors on held-out windows.
\Cref{tab:supp-share} adds the errors on the training demonstrations and on $\dunl$ and lists the values at every share.

\noindent\textbf{Future prediction improves on $\dunl$, the readout hardly.}
At 20\%, the three models differ in what they train on in $\dunl$: the few-action model on nothing, the mixed model on the videos, and the all-action model on the videos and the actions (\cref{tab:supp-share}).
On $\dunl$, the mixed model predicts the future almost as well as on its training windows and as well as the all-action model, whereas the error of the few-action model is about four times that on its training windows.
With the recorded future, however, the mixed model gains little on $\dunl$ over the few-action model, which never trains on these demonstrations.
The all-action model, which trains on these actions, gains more than three times as much.
With the imagined future, the open-loop error of the few-action model on $\dunl$ is more than twice that of the mixed model.
On held-out windows, the mixed model also matches the all-action model in future-prediction error and the few-action model in readout error.
Video-only demonstrations thus train future prediction and leave the action readout almost unchanged.
The large open-loop error of the few-action model on $\dunl$ therefore comes mainly from future prediction.

\noindent\textbf{Shares.}
\Cref{tab:supp-share} lists the values of \cref{fig:factorshare}, together with the errors on $\dunl$ and the IDM error.
The models are those of \cref{fig:main}a, except the few-action model at 20\%.
This model is a one-stage run of 9,000 steps, with a five-track success of 45.1\%.
This run trains like the other few-action models, whereas the 20\% point of \cref{fig:main}a uses the model of \cref{tab:main}.
The training windows come from the 100 demonstrations of the 2\% split, and the 0\% model trains on their videos only.
The IDM error follows the same trends as the readout error.

\begin{table*}[t]
\centering
\scriptsize
\setlength{\tabcolsep}{4.2pt}
\begin{tabular}{@{}llccccccccc@{}}
\toprule
& & \multicolumn{3}{c}{Future-prediction error} & \multicolumn{3}{c}{Readout error (mm)} & \multicolumn{2}{c}{Open-loop error (mm)} & IDM error (mm) \\
\cmidrule(lr){3-5}\cmidrule(lr){6-8}\cmidrule(lr){9-10}\cmidrule(l){11-11}
Model & Share & Training & Held-out & $\dunl$ & Training & Held-out & $\dunl$ & Training & $\dunl$ & Held-out \\
\midrule
Mixed & 0\% & .087 & .229 & .084 & 116.0 & 113.2 & 113.7 & 116.5 & 114.7 & 251.6 \\
\midrule
Few-action & 2\% & .028 & .428 & .412 & 3.1 & 36.7 & 37.1 & 3.0 & 48.9 & 38.8 \\
Mixed & 2\% & .045 & .249 & .131 & 4.1 & 20.1 & 18.2 & 4.0 & 21.5 & 26.1 \\
\midrule
Few-action & 5\% & .042 & .385 & .350 & 3.7 & 20.2 & 20.3 & 3.6 & 38.4 & 22.9 \\
Mixed & 5\% & .060 & .234 & .125 & 5.4 & 11.7 & 12.1 & 5.1 & 16.1 & 15.3 \\
\midrule
Few-action & 10\% & .054 & .330 & .301 & 4.1 & 12.9 & 13.4 & 4.0 & 31.5 & 15.6 \\
Mixed & 10\% & .070 & .232 & .111 & 5.9 & 9.4 & 10.1 & 5.5 & 13.5 & 12.2 \\
\midrule
Few-action & 20\% & .066 & .277 & .269 & 4.7 & 9.0 & 10.4 & 4.9 & 28.1 & 11.3 \\
Mixed & 20\% & .081 & .230 & .101 & 6.5 & 8.4 & 9.2 & 7.0 & 11.8 & 10.3 \\
\midrule
All-action & 100\% & .100 & .222 & .102 & 5.9 & 6.8 & 6.5 & 7.3 & 9.0 & 7.9 \\
\bottomrule
\end{tabular}
\caption{\textbf{Both parts across shares} (\cref{fig:factorshare}).
Each value averages 128 windows of the 9,000-step models.
Training windows come from the 2\% video-action demonstrations, and held-out windows from the 200 held-out demonstrations.
$\dunl$ windows come from the video-only demonstrations of the 20\% split.
The mixed model trains on the videos of $\dunl$ at every share, and the few-action model never trains on them.}
\label{tab:supp-share}
\end{table*}

\subsection{Where the few-action model fails}
\label{sec:supp-coverage}\label{sec:factors-coverage}

\begin{figure*}[t]
\centering
\input{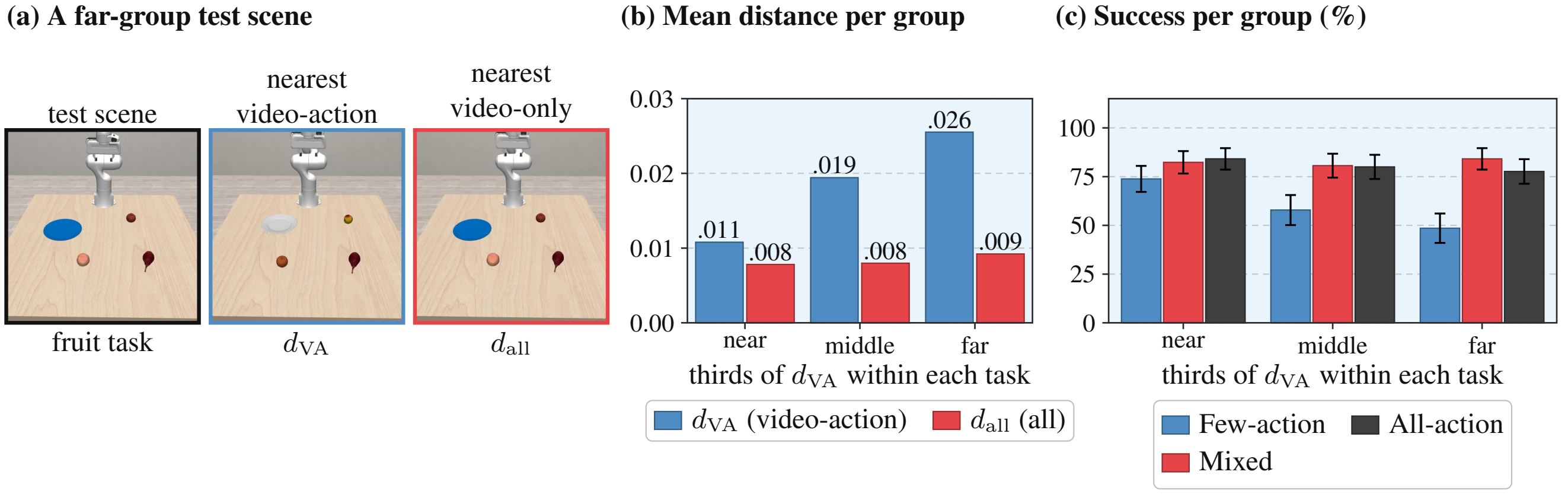}
\caption{\textbf{The few-action model fails in the test scenes farthest from its video-action demonstrations, and the mixed model does not.}
(a) A test scene of the fruit task in the far group, with its nearest video-action and video-only demonstration (front camera, initial frame).
$d_{\mathrm{VA}}$ and $d_{\mathrm{all}}$ are cosine distances between DINOv2 mean patch embeddings.
(b) Mean $d_{\mathrm{VA}}$ and $d_{\mathrm{all}}$ in the near, middle and far thirds of each task's test scenes by $d_{\mathrm{VA}}$.
(c) Success rate after 6,000 steps in each group, with 95\% confidence intervals.}
\label{fig:coverage}
\end{figure*}

\noindent\textbf{What the mechanism predicts.}
Future prediction that overfits to the training scenes fails outside them.
The few-action model should therefore lose most success in the test scenes farthest from its video-action demonstrations, and video-only demonstrations should remove this dependence.

\noindent\textbf{Distance to the nearest demonstration.}
We describe each scene by the DINOv2~\cite{oquab2024dinov2} embedding of its initial front-camera frame, the mean of the patch embeddings, and compare scenes by cosine distance.
For each Track~1 test scene, $d_{\mathrm{VA}}$ is the distance to the nearest video-action demonstration of the same task.
$d_{\mathrm{all}}$ is the same distance when video-only demonstrations also count.
We split the test scenes of each task into near, middle and far thirds by $d_{\mathrm{VA}}$ and compare the three models in each group (\cref{fig:coverage}).

\noindent\textbf{The gain grows with the distance.}
$d_{\mathrm{all}}$ is about the same in all three groups, because the video-only demonstrations contain a similar scene for every test scene; none of them is the test scene itself.
The gain of the mixed model over the few-action model grows from the near to the far group (\cref{fig:coverage}c).
Toward the far group, the few-action model loses much more success than the all-action model, and the mixed model loses none.

\noindent\textbf{Coverage, not scene difficulty.}
Scene difficulty cannot explain the pattern, because it would lower the all-action model as much as the few-action model.
The few-action model fails where its training scenes are far, and the video-only demonstrations provide similar scenes exactly there.

\noindent\textbf{Control for task difficulty.}
The groups are thirds within each task, so every task contributes equally to each group.
With a median split within each task, the farther half gains 32.0 points and the closer half 12.9 points after 6,000 steps.
The farther half gains more in 8 of the 10 tasks ($p<0.001$, one-sided permutation test within tasks).

\section{Evidence for the causal tests}
\label{sec:supp-idm}

This section supports \cref{sec:factors-causal}: action experts trained on a frozen video expert, and experts and futures exchanged between trained models.
The IDM error and the open-loop error follow \cref{sec:supp-probe}.

\subsection{An action expert on a frozen video expert}

The first test trains the video expert on videos alone and only then the action expert on few video-action demonstrations.

\noindent\textbf{A readout on a frozen video expert.}
Stage~1 is the 0\% model, whose video expert never trains on actions, and Stage~2 freezes this video expert and the state encoder, whose token also enters the video expert, and trains only the action expert (\cref{tab:frozen-pairs}).
On the 1,000 video-action demonstrations, this action expert far exceeds the few-action model, and trained for 9,000 steps, as long as the joint models, it nearly matches the mixed model (the paired interval of their difference includes zero).

\begin{table}[h]
\centering
\small
\setlength{\tabcolsep}{4pt}
\begin{tabular*}{\columnwidth}{@{\extracolsep{\fill}}lcc@{}}
\toprule
& \multicolumn{2}{c}{Actions of the action expert} \\
\cmidrule{2-3}
Frozen video expert & 1,000 demos & 4,800 demos \\
\midrule
Few-action model & 62.3 & 54.4 \\
0\% model (videos only) & 72.0$^\ast$ & 76.4 \\
\bottomrule
\end{tabular*}
\caption{\textbf{An action expert trained on a frozen video expert.}
Track~1 success rate (\%) at 20\% after 3,000 steps of the action expert; the few-action and the mixed model reach 60.4 and 81.8 (\cref{tab:breadth}).
$^\ast$79.4 after 9,000 steps, the pair of \cref{fig:ceiling}a.}
\label{tab:frozen-pairs}
\end{table}

\begin{table}[h]
\centering
\small
\setlength{\tabcolsep}{3pt}
\resizebox{\columnwidth}{!}{%
\begin{tabular}{@{}llcccc@{}}
\toprule
& & \multicolumn{2}{c}{Future-prediction error} & \multicolumn{2}{c}{Open-loop error (mm)} \\
\cmidrule(lr){3-4}\cmidrule(l){5-6}
Video expert & Readout & $\dlab$ & $\dunl$ & $\dlab$ & $\dunl$ \\
\midrule
0\% model & 1,000 & .091 & .084 & 11.2 & 12.5 \\
0\% model & 4,800 & .091 & .084 & 11.7 & 11.1 \\
Few-action & 1,000 & .072 & .268 & 5.3 & 27.8 \\
Few-action & 4,800 & .072 & .268 & 11.3 & 30.0 \\
\bottomrule
\end{tabular}}
\caption{\textbf{A video expert that predicts poorly caps the readout.}
Probes of the four action experts of \cref{tab:frozen-pairs} on 128 windows of each set: the 1,000 video-action ($\dlab$) and the 3,800 video-only ($\dunl$) demonstrations.
The future-prediction and open-loop errors use noise in place of the future. With the recorded future at $\tau{=}0.25$ (\cref{eq:ero}), the readouts trained on 4,800 actions have a readout error on $\dunl$ of 10.5\,mm on the 0\% model and 8.8\,mm on the few-action video expert.
Only the readouts trained on 4,800 actions train on the actions of $\dunl$.}
\label{tab:supp-ceiling}
\end{table}

\noindent\textbf{A frozen video expert that predicts poorly.}
On the frozen video expert of the few-action model, an action expert trained on all 4,800 actions succeeds less often than one trained on the 1,000 of $\dlab$ (\cref{tab:frozen-pairs}).
\Cref{tab:supp-ceiling} probes the four action experts.
The video expert of the few-action model predicts the future of $\dlab$, on which it trains, but not that of $\dunl$.
A readout trained on all 4,800 actions reads the recorded future of $\dunl$ accurately, yet its open-loop error there stays as high as that of the readout trained on $\dlab$ alone.
Its open-loop error on $\dlab$, where its video expert predicts well, doubles relative to that readout.
On the 0\% video expert, which predicts both sets, the extra actions hardly change these errors.

\subsection{Exchanged experts}

The second test exchanges the experts of trained models.
We give the full open-loop table behind \cref{fig:ceiling}b.

\begin{table}[t]
\centering
\small
\newcommand{\diagb}[1]{\cellcolor{CGrid}\textbf{#1}}
\resizebox{\columnwidth}{!}{%
\begin{tabular}{@{}lccc@{}}
\toprule
& \multicolumn{3}{c}{Action expert from} \\
\cmidrule(l){2-4}
Video expert from & Few-action & Mixed & All-action \\
\midrule
Few-action & \diagb{28.7} & 30.6 & 30.2 \\
Mixed & 18.5 & \diagb{13.8} & 18.5 \\
All-action & 15.0 & 15.4 & \diagb{11.9} \\
\bottomrule
\end{tabular}}
\caption{\textbf{The video expert sets the open-loop error on the video-only demonstrations.}
Open-loop error (mm) on 128 windows of the 3,800 video-only demonstrations, after 6,000 steps.
Each cell pairs the video expert of one model with the action expert of another; shaded cells are the original models.
Only the all-action model trains on the actions of these demonstrations.}
\label{tab:dv-swap}
\end{table}

\noindent\textbf{Exchanging experts in open loop.}
The video expert determines the open-loop error on $\dunl$, whichever action expert predicts the actions (\cref{tab:dv-swap}).
With the video expert of the few-action model, every action expert has a far higher error on $\dunl$ than with the video expert of the mixed or the all-action model, and this includes the action expert of the few-action model.

\subsection{Exchanged futures}

In closed loop, we exchange what the video expert produces: the imagined future as frames.

\begin{table}[h]
\centering
\small
\setlength{\tabcolsep}{4pt}
\begin{tabular*}{\columnwidth}{@{\extracolsep{\fill}}lcc@{}}
\toprule
& \multicolumn{2}{c}{Actions read by} \\
\cmidrule{2-3}
Future frames from & few-action model & mixed model \\
\midrule
Few-action model & 59.8 & 63.1 \\
Mixed model & 77.8 & 81.0 \\
0\% model & 76.8 & 82.0 \\
\bottomrule
\end{tabular*}
\caption{\textbf{Success follows the model that predicts the future.}
Track~1 success rate (\%) at 20\%: the action expert of one model infers the actions from the future frames that another model denoises in ten steps; with its own future, a model first denoises this future in ten steps and then reads the actions from it.}
\label{tab:exchange}
\end{table}

\noindent\textbf{Exchanging imagined futures as frames.}
Success follows the model that imagines the future (\cref{tab:exchange}).
Model A denoises its future in ten steps, and the action expert of model B reads these frames at $\tau{=}0$, with an empty instruction and no state, as in its IDM samples.
It thus receives the future in an input format it trained on.
Given the future of the mixed or of the 0\% model, the action expert of the few-action model rises to within a few points of the mixed model; given the future of the few-action model, the action expert of the mixed model falls to the level of the few-action model.

\section{Evidence for the collection rule}
\label{sec:supp-collect}

This section supports \cref{sec:collect}: the new demonstrations and the two steps of the rule.

\subsection{New demonstrations and protocol}
\label{sec:supp-prospective}

\noindent\textbf{New demonstrations.}
We record new demonstrations with VLABench's scripted expert in four settings: new layouts in the original appearance; the unseen object categories of Track~2 in the original appearance; the room and the textures of Track~6 with the original objects (the new appearance, or new room); and this room with the unseen objects.
Every setting uses new layouts and provides 100 video-only demonstrations per task for training (75 for insert\_flower in the last setting) and 5 per task for the probes; the settings without a track of the benchmark also provide 50 test layouts per task.
The three sets of a setting share no layout.
In select\_book, select\_chemistry\_tube and select\_painting, our scripted expert moves differently from the expert of the released demonstrations, and in insert\_flower it grasps with a flipped yaw.
New video-action demonstrations therefore cover the other six tasks, with 10 per task, and comparisons with and without them use these six tasks; the videos cover all tasks.

\noindent\textbf{Protocol.}
Every run continues the 20\% mixed model of \cref{fig:main}a for 1,500 steps, with the batch size and the schedule of the continuation protocol.
Half of each batch replays $\dlab$, a quarter replays $\dunl$, and a quarter holds the new video-only demonstrations; with new video-action demonstrations, the four sources take a quarter each.
The control replays $\dlab$ and $\dunl$ in equal parts.
We test on 500 new layouts (new layouts), on Track~6 (new appearance) and on Track~2 (unseen objects), with about 50 episodes per task; the new-appearance configurations have a second training run (\cref{tab:prospective-seed}), all others one.
The readout errors use the probe windows of the six tasks, as in \cref{tab:predict}.

\subsection{Step 1: videos of the new condition}
\label{sec:supp-step1}

Step~1 of the rule records videos of the new condition.
This subsection gives the full results of the sequence of \cref{fig:steps} and the test with videos of two changes recorded separately.

\noindent\textbf{Continual learning.}
We add three changes to one model one after another, as in continual learning: new layouts, then the unseen objects, then the new room with the unseen objects (\cref{fig:steps,tab:chain}).
Each step continues the model of the step before for 1,500 steps and replays the earlier data together with the demonstrations of its own step: $\dlab$, $\dunl$ and the new demonstrations of the earlier steps (continual learning with replay).
With video-only demonstrations alone, success on the scenes of each step rises over the control, and the model after the third step keeps its success on Track~1 and on the scenes of the earlier steps.
On the unseen objects and in the new room with the unseen objects, 10 video-action demonstrations per task add to the videos on the six tasks that receive them, and they cost no success on Track~1.
Over the four VLABench settings, this gain is absent at the lowest readout ratio and present at the three higher ones (\cref{sec:supp-regions}).
On Track~2, which holds only 10 episodes of insert\_flower, the model with new video-action demonstrations solves none of these episodes, which lowers its mean over all tasks.

\begin{table*}[t]
\centering
\small
\setlength{\tabcolsep}{5pt}
\begin{tabular}{@{}lccccccccc@{}}
\toprule
& \multicolumn{2}{c}{Step 1: new layouts} & \multicolumn{2}{c}{Step 2: + unseen objects} & \multicolumn{2}{c}{Step 3: + new room} & \multicolumn{3}{c}{After step 3, all tasks} \\
\cmidrule(lr){2-3}\cmidrule(lr){4-5}\cmidrule(lr){6-7}\cmidrule(l){8-10}
New demonstrations at every step & all & six & all & six & all & six & Track~1 & layouts & Track~2 \\
\midrule
\oscChainRows
\bottomrule
\end{tabular}
\caption{\textbf{Continual learning: one model, three changes in sequence.}
Success rate (\%) on the test scenes of each step, right after the step (500 new layouts, Track~2, and 450 episodes in the new room with the unseen objects), over all tasks and over the six tasks with new video-action demonstrations; right: the model after the third step on the earlier scenes.
The control trains for the same steps on $\dlab$ and $\dunl$ alone.}
\label{tab:chain}
\end{table*}

\noindent\textbf{Videos of two changes recorded separately.}
\label{sec:supp-compose}
Does a model need videos that show two changes together?
We test in the new room with the unseen objects, on 450 episodes in nine tasks (insert\_flower has no test layouts in this setting), a combination that only the last model of \cref{tab:compose-main} sees in its videos.
All models continue the 20\% mixed model for 1,500 steps under the protocol of \cref{sec:supp-prospective}, with the same share of new video-only demonstrations in each batch and no new actions.
Videos of the unseen objects in the original appearance raise success over the control, and so do videos of the new room with the original objects (\cref{tab:compose-main}).
A model that receives half of each gains almost the sum of the two gains and equals the model that trains on videos of the combination itself.

\subsection{Step 2: where actions are needed}
\label{sec:supp-regions}

Step~2 adds video-action demonstrations where the readout does not transfer.
We first show on RoboTwin~2.0 that videos alone can fall short and then test the readout error as the criterion on VLABench.

\noindent\textbf{Probe windows.}
We apply the probes of \cref{sec:factors-probes} to 128 windows per set, with the same windows and noise for every model.
On RoboTwin~2.0, the randomized windows come from demonstrations 450 to 499 of each task and the clean windows from demonstrations 45 to 49.
No model trains on the actions of the randomized windows, but the models with randomized video-only demonstrations train on their videos.
The clean-only placement trains on the actions of the clean windows.
The errors in millimeters average the end-effector position error of both arms over the chunk.

\begin{table}[h]
\centering
\small
\setlength{\tabcolsep}{3pt}
\resizebox{\columnwidth}{!}{%
\begin{tabular}{@{}llccccc@{}}
\toprule
& & \multicolumn{3}{c}{Randomized windows} & \multicolumn{2}{c}{Clean windows} \\
\cmidrule(lr){3-5}\cmidrule(l){6-7}
Placement & Video-only & $e_{\mathrm{fp}}$ & Readout & Open-loop & $e_{\mathrm{fp}}$ & Readout \\
\midrule
Clean only & none & .681 & 12.7 & 23.5 & .107 & 3.0 \\
Clean only & randomized & .220 & 17.4 & 17.5 & .124 & 3.5 \\
Both types & none & .320 & 4.4 & 9.2 & .253 & 3.4 \\
Both types & both & .227 & 5.0 & 7.5 & .136 & 3.7 \\
\bottomrule
\end{tabular}}
\caption{\textbf{Without actions in a scene type, video-only demonstrations repair future prediction but not the readout.}
Probes of the three RoboTwin~2.0 placements of \cref{tab:regions} and of the both-types placement without video-only demonstrations, the 10\% few-action model of \cref{tab:rt-share}.
Readout and open-loop errors in mm.}
\label{tab:rt-probe}
\end{table}

\noindent\textbf{Videos repair future prediction, not the readout.}
Without actions in randomized scenes, the readout of the clean-only placement fails there, even where the video expert predicts the future well (\cref{tab:rt-probe}).
Its randomized video-only demonstrations lower the future-prediction error to the level of the both-types placement, but not the readout error.
In clean scenes, where both placements have actions, every model reads the actions accurately.
On VLABench, new layouts raise the readout error only slightly, and the new room more than doubles it (\cref{tab:predict}).
The end-effector heights of clean and randomized RoboTwin~2.0 demonstrations differ by 5.8\,mm in the median task, so the boundary between the two scene types is visual and not a change of actions.

\noindent\textbf{The readout error as a criterion (\cref{tab:predict}).}
The readout errors of \cref{tab:predict} come from the model before it trains on the new setting.
On RoboTwin~2.0, this is the clean-only placement without video-only demonstrations (\cref{tab:rt-probe}); it has the actions of every clean demonstration, so its known windows are windows it trained on.
On VLABench, it is the 20\% mixed model, and for the second step of \cref{tab:chain} the model of the step before; the errors are means over the six tasks with new video-action demonstrations, on held-out windows of the released demonstrations and on the probe windows of the new setting.
Each ratio needs only the probe windows of the new setting: 128 windows, on VLABench from 5 demonstrations per task.
The third step of \cref{tab:chain}, the new room with the unseen objects, is not a row of \cref{tab:predict}: there the readout error of the model of the step before rises from \oscLORKnown{} to \oscLORNew\,mm, a ratio of \oscLORRatio, and the video-action demonstrations raise success on the six tasks from \oscLORVid\% to \oscLORAct\%.
Its ratio lies below that of the new room alone and its gain above, so the four VLABench settings order by the ratio only in part.
The gain from actions on RoboTwin~2.0 compares two models with the actions of the 50 clean demonstrations per task and the videos of the randomized ones; the second, the 18\% model of \cref{tab:rt-share}, also has the actions of 50 randomized demonstrations per task.
Both were trained before the criterion was stated.
The VLABench settings are tested prospectively in \cref{sec:supp-prospective}.

\begin{table}[h]
\centering
\small
\setlength{\tabcolsep}{4pt}
\resizebox{\columnwidth}{!}{%
\begin{tabular}{@{}lccc@{}}
\toprule
& \multicolumn{2}{c}{Success (\%)} & Readout \\
\cmidrule(lr){2-3}
Demonstrations of the new setting & all tasks & six tasks & (mm) \\
\midrule
\oscProspectiveRows
\bottomrule
\end{tabular}}
\caption{\textbf{Video-action demonstrations of a new setting help in the new appearance, on the tasks that receive them, and not in new layouts.}
Continuations of the 20\% mixed model for 1,500 steps, tested on 500 new layouts and on Track~6; ``six tasks'' are the tasks with new video-action demonstrations.
Readout error on probe windows of the new setting.}
\label{tab:prospective}
\end{table}

\begin{table}[h]
\centering
\small
\setlength{\tabcolsep}{4pt}
\resizebox{\columnwidth}{!}{%
\begin{tabular}{@{}lcccc@{}}
\toprule
& \multicolumn{2}{c}{First run} & \multicolumn{2}{c}{Second run} \\
\cmidrule(lr){2-3}\cmidrule(l){4-5}
Demonstrations of the new appearance & all tasks & six tasks & all tasks & six tasks \\
\midrule
\oscSeedRows
\bottomrule
\end{tabular}}
\caption{\textbf{A second training run of the new-appearance configurations.}
Success rate (\%) on Track~6 of two runs with different seeds, over all tasks and over the six tasks with new video-action demonstrations; rows as in \cref{tab:prospective}.}
\label{tab:prospective-seed}
\end{table}

\noindent\textbf{Results (\cref{tab:prospective}).}
In the new layouts, the video-only demonstrations raise success, and 10 video-action demonstrations per task add nothing to them, although they lower the readout error.
In the new appearance, the videos raise success far more, and the video-action demonstrations add to them on the six tasks that receive them, in both training runs (\cref{tab:prospective-seed}).

\end{document}